\documentclass{article}

\PassOptionsToPackage{numbers,compress}{natbib}
\usepackage[main,final]{neurips_2026}

\usepackage[utf8]{inputenc} 
\usepackage[T1]{fontenc}    
\usepackage{hyperref}       
\usepackage{url}            
\usepackage{booktabs}       
\usepackage{amsfonts}       
\usepackage{nicefrac}       
\usepackage{microtype}      
\usepackage{xcolor}         

\usepackage{wrapfig}
\usepackage{placeins}
\usepackage{needspace}
\usepackage{multirow}
\usepackage{graphicx}
\usepackage{array}
\usepackage{amsmath}
\usepackage{tabularx}

\title{NeuroInk: Retinomorphic Spiking Sequence Modeling for Handwritten Text Recognition}

\author{%
\textbf{Xiubo Liang}$^{1}$,
\textbf{Jinxing Han}$^{1}$,
\textbf{Hongyi Duan}$^{1}$,
\textbf{Qizhen Jiang}$^{1}$,\\
\textbf{Yuke Li}$^{2}$,
\textbf{Haoqi Zhu}$^{2}$,
\textbf{Yu Zhao}$^{1}$,
\textbf{Hongzhi Wang}$^{1,2}$%
\thanks{Corresponding author: \texttt{hongzhiwang@zju.edu.cn}}\\[4pt]
$^{1}$ School of Software Technology, Zhejiang University, Ningbo, China\\
$^{2}$ NetEase Yidun AI Lab, Hangzhou, China
}

\begin{document}

\maketitle

\begin{abstract}
Static-input Spiking Neural Networks (SNNs) commonly create temporal dynamics by repeating the same image over multiple timesteps. For handwritten text recognition, however, this convention is input-redundant: the image contains no native event stream, while recognition depends on faint stroke fragments, degraded ink boundaries, and monotonic left-to-right alignment. We introduce NeuroInk, a retinomorphic spike-oriented recognizer that converts static handwriting into a low-timestep sequence of temporally ordered ink evidence. Instead of replaying identical frames, NeuroInk performs temporal ink transduction with quantized gates and positive gate-delta current modulation, decomposing each text-line image into coarse stroke-mass support and fine stroke-boundary evidence. The resulting evidence sequence is injected as time-varying currents into an adaptive spiking visual hierarchy, where high-frequency enhancement and mid-level detail reinjection are used to preserve fine ink structures during spiking propagation. For Connectionist Temporal Classification (CTC) decoding, two-dimensional spiking maps are read out as width-wise columnar sequences and processed by CTC-aligned association circuits that combine local horizontal context, global association, and selective trace memory. On the LAM benchmark, NeuroInk achieves a character error rate (CER) of 2.4\% on the validation split and 2.6\% on the test split using only two timesteps and greedy CTC decoding, without an external language model or lexicon. These results support the view that static-input SNN sequence recognition can benefit from co-designing sensory temporalization, spiking visual abstraction, and monotonic sequence association.
\end{abstract}

\section{Introduction}

Handwritten Text Recognition (HTR) maps a text-line image to a character sequence, commonly through a visual encoder and Connectionist Temporal Classification (CTC) alignment~\citep{graves2006ctc}. Convolutional, recurrent, and Transformer-based recognizers have substantially improved segmentation-free text recognition~\citep{shi2016crnn,puigcerver2017mdlstm,li2023trocr,li2025htrvt}. Yet this dense image-to-sequence formulation does not explicitly expose a property that becomes central for spike-oriented computation: discriminative handwriting evidence is often sparse, local, and stroke-level. Weak strokes, broken contours, faded boundaries, small gaps, and stroke terminals can separate visually similar characters and perturb the monotonic alignments learned by CTC. Historical manuscripts amplify this difficulty, as paper texture, bleed-through, faded ink, stroke degradation, and collection-specific variation make such cues harder to extract reliably~\citep{marti2002iam,cascianelli2022lam,sanchez2016read,meoded2025historicaltrocr}. Thus, offline HTR can be viewed not only as dense visual recognition followed by decoding, but also as a problem of preserving degraded ink evidence and organizing it along the writing direction.

Spiking Neural Networks (SNNs) appear well matched to sparse handwriting evidence because active spikes can support sparse accumulation and temporal propagation~\citep{yao2023spikedriven,shen2025step}. Recent Spiking Transformers have advanced spike-based visual recognition through spike-compatible attention, binary residual communication, efficient firing patterns, and hierarchical spiking representations~\citep{yao2023spikedriven,yao2024metaspikeformer,zhou2024qkformer,yao2025sdtv3}. However, these models primarily target generic visual recognition rather than line-level transcription. In typical static-image SNNs, the same image is repeated across timesteps, so temporal variation comes from simulation dynamics rather than input evidence~\citep{xue2025mitrqr}. This repeated-input convention is poorly suited to offline HTR: the image has no native event stream, yet recognition benefits from temporally organized stroke evidence; it is sensitive to high-frequency ink structures, whereas spiking membrane dynamics may attenuate fine details~\citep{fang2025maxformer}; and it requires CTC-aligned width-wise dependencies rather than image-level aggregation. Spike-HTR~\citep{liang2026spikehtr} introduced coarse-to-fine InkCoder evidence and a CTC-aware Length Reducer for handwriting.

A central design question in neuromorphic HTR is how sensory evidence enters the spiking architecture. We argue that a static text-line image should be converted into temporal evidence for spiking propagation that varies across timesteps, preserves stroke structure, and supports left-to-right character alignment. Repeating the same image over timesteps expands computation without separating complementary recognition cues. We therefore build on sensory temporalization: constructing temporally ordered evidence from a static input before spiking propagation. Consistent with static-to-temporal SNN encoding~\citep{qiu2023vtsnn,liang2026spikehtr}, we extend this approach using quantized gates and positive gate-delta modulation while treating coarse stroke support and fine boundary structure as complementary evidence phases. Ordering these phases before the spiking pathway turns a static line image into a low-timestep evidence sequence rather than a redundant stack of frames, shifting the role of time in SNN recognition from simulation overhead to evidence organization.

We  develop NeuroInk, a spike-oriented hybrid recognizer for historical HTR. As shown in Fig.~\ref{fig:overview}, NeuroInk performs retinomorphic temporal ink transduction, decomposing a static line image into coarse stroke support and fine boundary evidence. The resulting temporal ink evidence is converted into time-varying currents that drive a visual hierarchy of adaptive gated leaky integrate-and-fire (GLIF) neurons~\citep{yao2022glif}, where sparse spiking states form the main visual representation. To retain fine ink structures during spiking propagation, NeuroInk includes stroke-preserving enhancement and detail reinjection, followed by CTC-aligned association circuits for character-level and longer-range context over width-wise sequences.

NeuroInk uses a hybrid spiking architecture. Its visual and sequence pathways rely on sparse spiking states, while sensory transduction and CTC readout use continuous operations. On the LAM validation split, NeuroInk achieves a character error rate (CER) of 2.4\% using only two timesteps. Our evaluation compares temporal ink evidence with repeated-frame input, examines supervision and association components, and reports spike activity and operation-level estimates. Our contributions are summarized as follows:
\begin{itemize}
    \item We extend sensory temporalization for static-input neuromorphic sequence recognition with quantized gates and positive gate-delta modulation.
    \item We instantiate this formulation for HTR with retinomorphic temporal ink transduction, decomposing static line images into coarse stroke support and fine boundary evidence for low-timestep propagation.
    \item We develop NeuroInk, a spike-oriented hybrid recognizer that couples temporal ink evidence with adaptive GLIF visual encoding, detail-oriented feature reinjection, columnar readout, and CTC-aligned association circuits.
    \item We evaluate recognition accuracy, repeated-frame controls, component ablations, spike activity, and operation-level estimates that distinguish binary-input-driven operators from continuous computation.
\end{itemize}

\section{Related Work}

\subsection{Historical HTR and Degraded Stroke Evidence}

Historical HTR differs from standard OCR and scene-text recognition because accurate transcription depends not only on sequence decoding, but also on preserving degraded stroke evidence before alignment. CTC remains a standard objective for unsegmented line recognition~\cite{graves2006ctc}, and convolutional, recurrent, and multidimensional recurrent recognizers provide important segmentation-free baselines~\cite{shi2016crnn,puigcerver2017mdlstm}. Autoregressive scene-text recognizers, pretrained Transformer-based OCR models, and recent HTR-specific architectures have further improved contextual decoding, visual-language modeling, and line-level representation learning~\cite{bautista2022parseq,li2023trocr,li2025htrvt,zhang2025imtlmnet,kim2026drethtr}.

Historical manuscripts introduce stronger degradation, script variability, and collection-specific artifacts. IAM, LAM, and READ2016 provide representative benchmarks~\cite{marti2002iam,cascianelli2022lam,sanchez2016read}, and recent assessments continue to highlight document artifacts and collection shifts as practical obstacles~\cite{romein2025htrengines,meoded2025historicaltrocr}. Existing artificial neural network (ANN) pipelines can learn stroke-sensitive features, but they typically treat ink evidence as a dense visual signal rather than as a source of temporal input structure or sparse computation. This motivates a document-specific interface that converts degraded ink evidence into temporally ordered recognition input.

\subsection{Spiking Visual Backbones}

SNNs are attractive for sparse evidence streams because binary spike events can reduce dense multiply-accumulate operations to activity-dependent accumulations in spike-driven weighted operators, a long-standing motivation for energy-aware and neuromorphic computing~\cite{horowitz2014computing,frank2026hiaer,li2026neuromc}. Direct SNN training has been enabled by surrogate gradients and spatio-temporal backpropagation~\cite{wu2018stbp,neftci2019surrogate}, while residual architectures and adaptive neurons improve depth, optimization stability, and neuronal dynamics~\cite{fang2021sew,yao2022glif,xu2026carebn}. Recent spiking vision research has extended these foundations to Transformer-style visual backbones. Spikformer introduces spike-form query, key, and value tensors~\cite{zhou2023spikformer}; Spike-driven Transformer redesigns attention and residual pathways toward addition-dominated binary spike communication~\cite{yao2023spikedriven}; and QKFormer sparsifies token or channel mixing through spike-form Q-K attention~\cite{zhou2024qkformer}.

At larger scale, Meta-SpikeFormer, SpikingResformer, SDT-V3, and Spikingformer improve multi-stage representation learning, firing efficiency, and scalable spiking backbone design~\cite{yao2024metaspikeformer,shi2024spikingresformer,yao2025sdtv3,zhou2026spikingformer}. Complementary directions refine spike-driven conversion, addition-only attention, spatio-temporal aggregation, multi-scale fusion, and positional augmentation~\cite{hwang2024spikedattention,guo2025a2os2a,lee2025spiking,zhang2025staasnn,hua2025msvit,deng2026transpikformer,zheng2024signalsgn}. These works advance generic spiking vision, but line-level HTR imposes a different geometry: degraded stroke evidence has to remain usable through height-to-width sequence collapse and blank-heavy monotonic decoding.

\subsection{Temporal Evidence for Spiking HTR}

HTR requires reliable extraction of degraded ink before CTC decoding. Bipolar self-attention and spiking relative positional encoding indicate that binary spike attention often requires different treatment of polarity, normalization, and positional-distance constraints from ANN attention~\cite{wang2025bsa,lv2025rpe}. Frequency-domain analysis further suggests that spiking neurons can act as network-level low-pass filters~\cite{fang2025maxformer}, motivating explicit preservation of weak strokes and fine contours for CTC recognition. Static-to-temporal encoding motivates task-dependent evidence schedules~\cite{qiu2023vtsnn}. MI-TRQR instead quantifies and suppresses redundancy in spike features across steps~\cite{xue2025mitrqr}. In handwriting recognition, online/offline fusion similarly suggests that complementary stroke cues can be useful before high-level decoding~\cite{lodh2025onlineoffline}. Spike-HTR~\cite{liang2026spikehtr} introduced coarse-to-fine InkCoder evidence and a CTC-aware Length Reducer for blank-dominated widths. NeuroInk retains the post-encoder width positions and modulates retinal relay currents using quantized gates and their positive inter-step changes.

\section{Method}
\label{sec:method}

\begin{figure}[t]
\centering
\includegraphics[width=\linewidth]{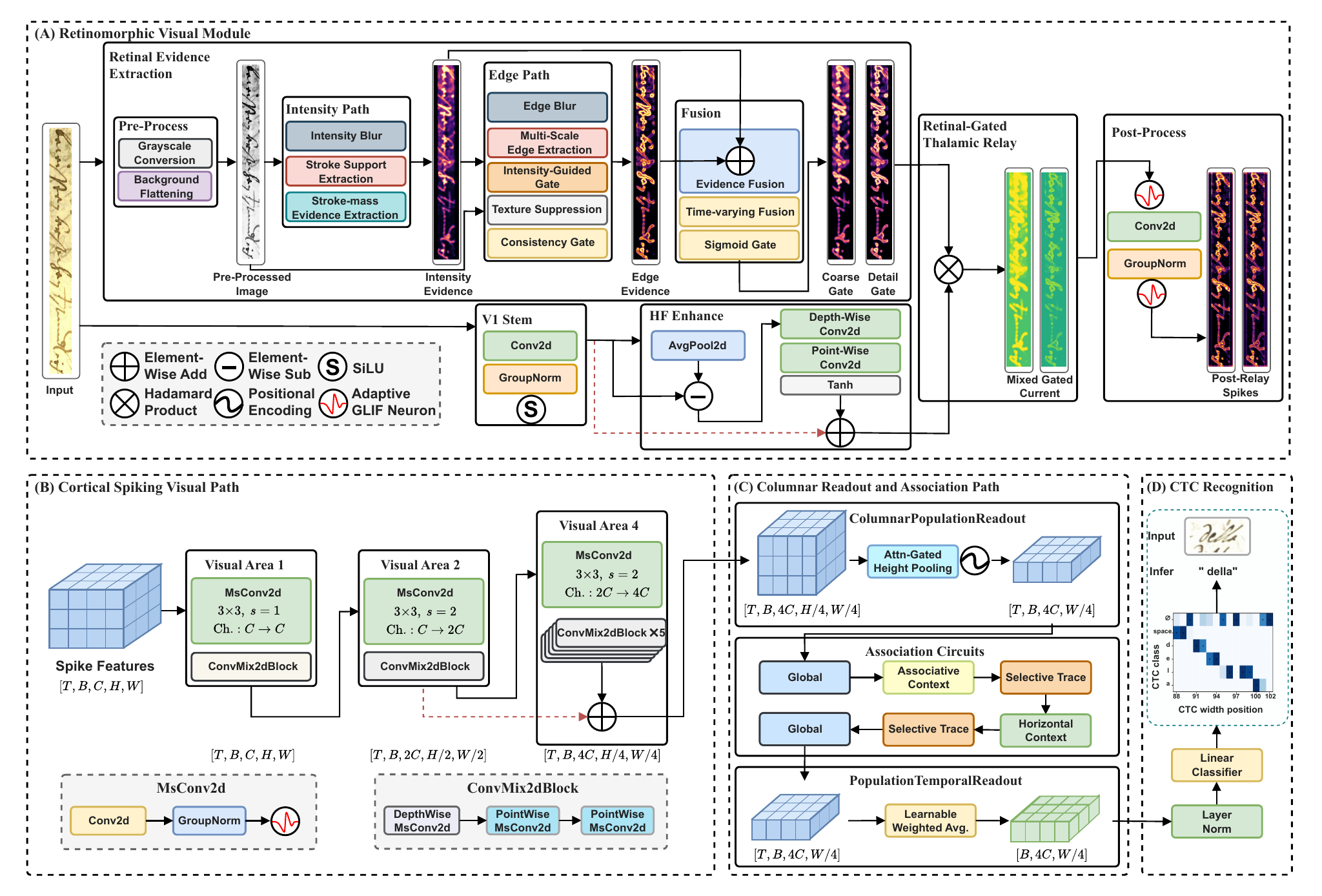}
\vspace{-8pt}
\caption{
Overview of the NeuroInk architecture.
(A) The retinomorphic visual module estimates time-varying retinal evidence from complementary intensity and boundary pathways, and converts this evidence into bounded gates that modulate receptive-field features through a retinal-gated relay.
(B) The spike-oriented visual path processes the post-relay currents with multi-step synaptic convolutional blocks while postponing height collapse and preserving the writing-direction axis for sequence decoding.
(C) The columnar readout collapses height into a width-indexed sequence, which is refined by global, associative, selective-trace, and horizontal context circuits before temporal population readout.
(D) The CTC head maps width positions to character logits, from which the transcription is decoded.
}
\label{fig:overview}
\vspace{-10pt}
\end{figure}

Spike-oriented HTR must bridge a static-to-dynamic mismatch between degraded line images and multi-step spiking computation. Rather than obtaining temporal activity from repeated static presentation or premature hard thresholding, NeuroInk derives ordered ink-evidence gates that expose broad stroke support before finer boundary cues. These gates modulate shallow receptive-field features through a retinal-gated relay, after which hierarchical spike-state encoding, width-wise association circuits, and CTC decoding produce the transcription (Fig.~\ref{fig:overview}).

\subsection{Overview}
\label{sec:method_overview}

Let $\mathbf{x}\in\mathbb{R}^{B\times C\times H\times W}$ denote a batch of line images, where $B$, $C$, $H$, and $W$ are batch size, input channels, height, and width, respectively; the width axis follows the writing direction. NeuroInk first forms a shallow receptive-field representation, derives a temporally ordered retinal gate sequence, and combines them through relay currents:
\begin{equation}
\mathbf{F}_0=\phi_{\mathrm{stem}}(\mathbf{x}),\qquad
\mathbf{G}_{1:T}=\mathcal{G}(\mathbf{x}),\qquad
\mathbf{J}_{1:T}=\mathcal{R}(\mathbf{F}_0,\mathbf{G}_{1:T}).
\label{eq:overview_current}
\end{equation}
Here, $T$ is the number of simulation steps, $\phi_{\mathrm{stem}}$ is a continuous receptive-field stem, $\mathcal{G}$ is the retinomorphic temporal transducer, and $\mathcal{R}$ is a retinal-gated relay that maps the static feature map and temporal gates to a sequence of driving currents. The stem and transducer remain continuous before spike-state conversion, which helps preserve weak ink evidence that may be lost under premature binarization. The resulting currents are processed by hierarchical spike-oriented visual encoding, height-collapsing columnar readout, width-wise association, temporal population readout, and CTC classification.

To make the spike-state computation explicit, we use $\operatorname{SN}(\cdot)$ to denote an adaptive spike-state transition and define a multi-step synaptic operator as
\begin{equation}
\tilde{\mathbf{X}}
=
\mathcal{N}_{q}\!\left(\mathcal{K}_{q}(\mathbf{X})\right),
\qquad
\operatorname{Syn}_{q}(\mathbf{X};\mathcal{K}_{q})
=
\operatorname{SN}(\tilde{\mathbf{X}})
+
\alpha_{\mathrm{tr}}\tilde{\mathbf{X}},
\qquad
q\in\{1\mathrm{D},2\mathrm{D}\}.
\label{eq:synop}
\end{equation}
Here, $\mathcal{K}_{q}$ is a 1D or 2D convolutional synapse, $\mathcal{N}_{q}$ is the corresponding normalization, and $\alpha_{\mathrm{tr}}$ controls a learnable residual dense trace included in the low-timestep setting. This notation separates the spike-generating branch from the trace branch and clarifies which operators are organized around multi-step spike states. NeuroInk is therefore a spike-oriented hybrid OCR recognizer: dense evidence construction is retained before spike-state conversion, while the post-relay visual pathway and the local or pointwise branches of the association blocks are formulated as multi-step synaptic operators. Compact dense or gated sequence mixers are kept for width-wise evidence propagation. Tensor resolutions, extractor details, surrogate gradients, and implementation constants are provided in Appendix~\ref{app:method_details}.

\subsection{Retinomorphic Temporal Transduction}
\label{sec:retinomorphic_transduction}

Historical handwriting often contains uneven stroke mass, low-contrast ink, bleed-through, paper texture, and broken contours. NeuroInk constructs spike-driving evidence from two complementary sources before spike-state conversion. The intensity branch estimates locally dark stroke support after compensating for slowly varying background, while the boundary branch emphasizes local edge responses that are important for thin contours, character-separating gaps, stroke endings, and diacritics. A local-support filtering step suppresses isolated texture responses while retaining boundary responses that co-occur with coherent low-contrast stroke evidence.

The two evidence maps are scheduled over a short spiking horizon and converted into bounded gates:
\begin{equation}
\begin{gathered}
\mathbf{E}_{t}
=
(1-\omega_t)\Psi_{\mathrm{int}}(\mathbf{x})
+
\omega_t\Psi_{\mathrm{bd}}(\mathbf{x}),
\\
\mathbf{G}_t
=
Q_L\!\left[
\sigma\!\left(\kappa_t(\mathbf{E}_t-\tau_t)\right)
\right].
\end{gathered}
\label{eq:retinal_gate}
\end{equation}
Here, $\Psi_{\mathrm{int}}$ and $\Psi_{\mathrm{bd}}$ denote the intensity and boundary evidence extractors, $\omega_t$ controls their temporal mixture, $\tau_t$ and $\kappa_t$ define the threshold and sharpness schedules, and $Q_L$ maps the gate to $L$ discrete levels with a straight-through estimator (STE) during training. Under this schedule, early gates are biased toward broad stroke support, whereas later gates become more boundary-selective; the spiking pathway therefore receives an ordered coarse-to-detail sequence rather than redundant static replays.

\subsection{Spike-Oriented Visual-to-Sequence Encoding}
\label{sec:visual_to_sequence}

The receptive-field pathway produces $\mathbf{F}_0$ with a lightweight high-frequency residual path that augments local stroke-detail responses before relay modulation. The retinal-gated relay then modulates the feature map with both persistent gate magnitude and newly emerging evidence:
\begin{equation}
\begin{gathered}
\mathbf{J}_t
=
\mathbf{F}_0\odot
\left(c_{\mathrm{tonic}}+c_{\mathrm{phasic}}\mathbf{A}_t\right),
\\
\mathbf{A}_t
=
\operatorname{clip}_{[0,1]}
\left(w_g\mathbf{G}_t+w_{\Delta}[\mathbf{G}_t-\mathbf{G}_{t-1}]_+\right),
\qquad
\mathbf{G}_0=\mathbf{0}.
\end{gathered}
\label{eq:relay}
\end{equation}
The tonic term keeps a baseline receptive-field current, the gate-magnitude term follows stable ink evidence, and the positive-delta term responds to positive gate changes. With $\mathbf{G}_0=\mathbf{0}$, the first-step difference equals $\mathbf{G}_1$; reversing gate order also changes relay currents. This design keeps a baseline current while allowing later boundary-biased gates to modulate the post-relay input.

Post-relay currents are converted into multi-step visual states by adaptive GLIF units. Here $\mathbf{I}_t$ denotes the layer-wise synaptic current, derived initially from $\mathbf{J}_t$. The membrane state and spike output are updated as
\begin{equation}
\mathbf{U}_t
=
\lambda\mathbf{U}_{t-1}\odot
\left(1-\rho\,\operatorname{stop}(\mathbf{S}_{t-1})\right)
+
\gamma\mathbf{I}_t,
\qquad
\mathbf{S}_t
=
\Theta(\mathbf{U}_t-\vartheta).
\label{eq:glif}
\end{equation}
The decay $\lambda$, reset strength $\rho$, input gain $\gamma$, and threshold $\vartheta$ are learnable, and are channel-wise in the main configuration. The operator $\operatorname{stop}(\cdot)$ denotes stop-gradient in the reset branch. The forward pass uses the hard threshold $\Theta(\cdot)$, while gradients are propagated with a surrogate function specified in Appendix~\ref{app:method_details}. This update retains the integrate--fire structure while allowing different feature channels to use different temporal integration and reset dynamics.

The visual pathway contains three stages with increasing channel capacity and decreasing spatial resolution. Each stage uses multi-step synaptic convolutions for local stroke geometry and pointwise channel mixing, as illustrated in Fig.~\ref{fig:overview}(B). A gated dual-resolution injection passes intermediate stroke-detail features to the final visual stage without replacing the higher-level spike-state representation. The final 2D visual state is collapsed along height by an attention-gated columnar readout, producing a width-indexed sequence aligned with the writing direction. A lightweight positional encoding is then added along the width axis before association.

\subsection{Synaptic Association and CTC Training}
\label{sec:association_ctc}

\begin{figure*}[t]
\centering
\includegraphics[width=\linewidth]{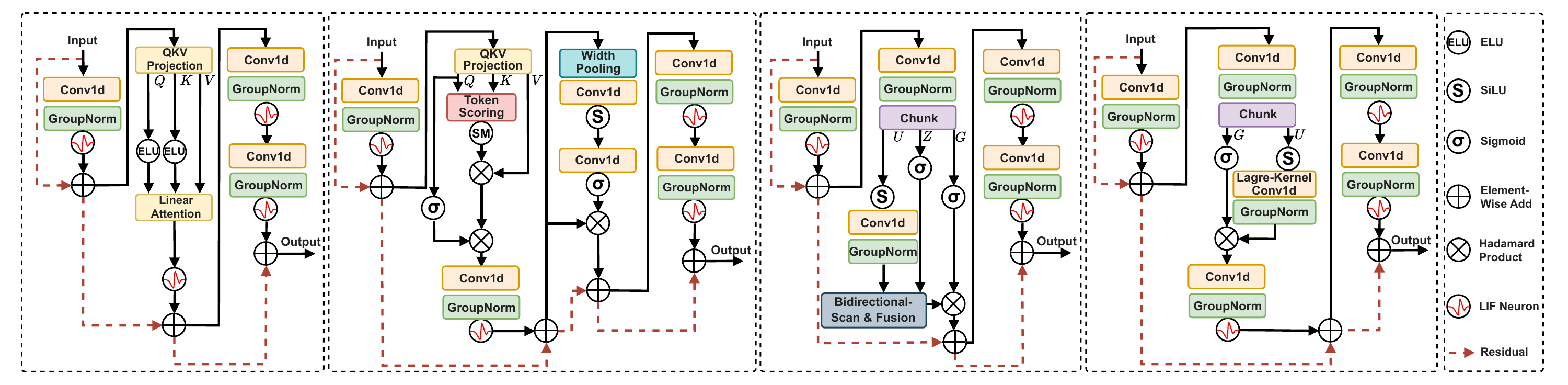}

\makebox[\linewidth][l]{%
\begin{minipage}[t]{0.20\linewidth}\centering\small (a) Global View\end{minipage}%
\begin{minipage}[t]{0.28\linewidth}\centering\small (b) Associative Context\end{minipage}%
\begin{minipage}[t]{0.22\linewidth}\centering\small \hspace*{0.006\linewidth}(c) Selective Trace\end{minipage}%
\begin{minipage}[t]{0.23\linewidth}\centering\small \hspace*{0.004\linewidth}(d) Horizontal View\end{minipage}%
\begin{minipage}[t]{0.08\linewidth}\centering\small\end{minipage}%
}
\vspace{-15pt}
\caption{
Width-wise synaptic association modules in NeuroInk.
After columnar readout, the visual state is represented as a width-indexed sequence along the writing direction.
The four panels show the reusable sequence mixers used by the association pathway:
(a) positive-kernel global integration,
(b) associative context mixing,
(c) selective bidirectional trace, and
(d) large-kernel horizontal context.
The main layout instantiates these mixers in the order
(a)~$\rightarrow$~(b)~$\rightarrow$~(c)~$\rightarrow$~(d)~$\rightarrow$~(c)~$\rightarrow$~(a).
}
\label{fig:association_modules}
\vspace{-10pt}
\end{figure*}

After columnar readout, each simulation step $t$ contains a sequence indexed by width position $w$. This sequence remains ambiguous because adjacent characters can share strokes, degraded gaps can collapse, and many latent CTC positions may correspond to blanks. NeuroInk therefore refines the sequence with width-wise association circuits that propagate evidence without making repeated dense width-by-width attention maps the primary sequence operator. Fig.~\ref{fig:association_modules} shows the association pathway in Fig.~\ref{fig:overview}(C).

The association modules follow a common residual organization. For an input width sequence $\mathbf{H}$, a block applies a local synapse, a sequence mixer, and a pointwise channel integrator:
\begin{equation}
\begin{gathered}
\mathbf{H}^{(1)}
=
\mathbf{H}
+
\operatorname{Syn}_{1\mathrm{D}}(\mathbf{H};\operatorname{DWConv}^{k}_{1d}),
\qquad
\mathbf{H}^{(2)}
=
\mathbf{H}^{(1)}
+
\mathcal{M}_{\mathrm{seq}}(\mathbf{H}^{(1)}),
\\
\mathbf{H}^{+}
=
\mathbf{H}^{(2)}
+
\operatorname{Syn}_{1\mathrm{D}}\!\left(
\operatorname{Syn}_{1\mathrm{D}}(\mathbf{H}^{(2)};\operatorname{PWConv}_{1});
\operatorname{PWConv}_{2}
\right).
\end{gathered}
\label{eq:assoc_skeleton}
\end{equation}
Only the local and pointwise branches are written as $\operatorname{Syn}_{1\mathrm{D}}$; the middle branch is a compact width-wise mixer. The global mixer performs positive-kernel global integration over the width axis. The associative context mixer scores width positions, pools a compact line-level context, and redistributes it through token-dependent gates. The horizontal mixer uses large-kernel convolution to model local-to-mid-range continuity along the writing direction. The selective trace mixer performs gated bidirectional propagation and is defined below.

The selective trace modules are designed for CTC-style width sequences. They project the sequence into content, write-gate, and output-gate branches and perform bidirectional gated propagation:
\begin{equation}
\begin{gathered}
\mathbf{r}^{\rightarrow}_{w}
=
\delta\mathbf{r}^{\rightarrow}_{w-1}
+
\mathbf{z}_{w}\odot\mathbf{u}_{w},
\qquad
\mathbf{r}^{\leftarrow}_{w}
=
\delta\mathbf{r}^{\leftarrow}_{w+1}
+
\mathbf{z}_{w}\odot\mathbf{u}_{w},
\\
\mathcal{M}_{\mathrm{trace}}(\mathbf{H})_w
=
\mathbf{o}_{w}\odot
\frac{\mathbf{r}^{\rightarrow}_{w}+\mathbf{r}^{\leftarrow}_{w}}{2}.
\end{gathered}
\label{eq:trace}
\end{equation}
Here, $\mathbf{u}_{w}$ is the content written at width position $w$, $\mathbf{z}_{w}$ is the write gate, and $\mathbf{o}_{w}$ is the output gate. The states $\mathbf{r}^{\rightarrow}_{w}$ and $\mathbf{r}^{\leftarrow}_{w}$ denote directional memory traces accumulated from the left and right contexts, respectively; the forward trace summarizes evidence from preceding width positions, while the backward trace summarizes evidence from following positions. The decay factor $\delta$ controls how far evidence is propagated along the writing direction. The learned write gate depends on sequence features and receives neither CTC blank posteriors nor explicit boundary masks. Together, the four mixers provide complementary width-axis transformations using linear, gated-scan, or convolutional operators rather than repeated dense self-attention over all width pairs.

After association, the multi-step sequence is fused by temporal population readout and classified at each width position:
\begin{equation}
\begin{gathered}
\bar{\mathbf{H}}
=
\sum_{t=1}^{T}\boldsymbol{\beta}_t\odot\mathbf{H}^{+}_{t},
\qquad
\mathbf{O}
=
\boldsymbol{\xi}\odot\bar{\mathbf{H}}
+
(1-\boldsymbol{\xi})\odot\mathbf{H}^{+}_{T},
\\
\mathbf{L}_{w}
=
\mathbf{W}_{\mathrm{cls}}\operatorname{LN}(\mathbf{O}_{w})
+
\mathbf{b}_{\mathrm{cls}}.
\end{gathered}
\label{eq:readout_logits}
\end{equation}
Here, $\boldsymbol{\beta}_t$ are weights normalized across simulation steps and $\boldsymbol{\xi}$ is a learnable channel gate that interpolates between the weighted temporal population and the final-step state. The model is optimized with CTC, which marginalizes over monotonic alignments between width positions and transcription labels. An auxiliary CTC branch is attached to an intermediate visual stage to provide direct supervision for mid-level stroke features~\citep{ma2023deepspikelocal,ma2024auglocal}. The final objective includes a symmetric Kullback--Leibler (KL) divergence, denoted $\mathcal{D}_{\mathrm{SKL}}$:
\begin{equation}
\mathcal{L}
=
\mathcal{L}_{\mathrm{CTC}}(\mathbf{L},\mathbf{y})
+
\lambda_{\mathrm{aux}}\mathcal{L}_{\mathrm{CTC}}(\mathbf{L}^{\mathrm{aux}},\mathbf{y})
+
\lambda_{\mathrm{kl}}\mathcal{D}_{\mathrm{SKL}}(\mathbf{L},\mathbf{L}^{\mathrm{aux}}).
\label{eq:training_objective}
\end{equation}
The auxiliary CTC term shortens the supervision path to the intermediate visual representation, and the symmetric posterior-consistency term aligns intermediate and final predictions without treating either branch as a fixed teacher. During inference, only the main CTC logits are decoded.
\section{Experiments}
\label{sec:experiments}

We evaluate NeuroInk on line-level HTR using LAM, READ2016, and IAM. The main metrics are CER and word error rate (WER). Unless otherwise stated, NeuroInk results use target-only training, validation-based checkpoint selection, $T=2$, and greedy CTC decoding without beam search, lexicon constraints, autoregressive decoding, or external language models. Full dataset handling, preprocessing, model instantiation, optimization settings, and loss constants are provided in Appendix~\ref{app:experimental_protocol} and Appendix~\ref{app:method_details}.

\subsection{Main Results}
\label{sec:main_results}

Table~\ref{tab:lam_test_results} compares NeuroInk with published
line-level HTR systems on the LAM test set. For public baselines, we
report the published test-set numbers. For NeuroInk, we select the
checkpoint on the LAM validation split and decode greedily without an
external language model or lexicon. Since public rows may differ in
preprocessing, label normalization, checkpoint selection, and decoding
details, we use CER as the primary metric for this restricted comparison:
it measures character-level transcription fidelity and is less confounded
than WER by word-boundary and tokenization differences under greedy,
language-model-free decoding. Spike-HTR~\citep{liang2026spikehtr} reports a LAM test CER of 2.5\%, while NeuroInk obtains 2.6\% under a separate evaluation protocol. HTR-ConvText reports a lower WER (7.0\% versus 9.1\% for NeuroInk).

\begin{table}[!t]
\centering
\caption{Line-level HTR results on LAM. ``External'' denotes supervision or initialization beyond the LAM training split; $^\star$ marks results reported in the HTR-VT benchmark.}

\label{tab:lam_test_results}
\setlength{\tabcolsep}{3.0pt}
\renewcommand{\arraystretch}{1.05}
\small
\begin{tabular}{@{}llcccccc@{}}
\toprule
Method & Regime & External & Decode & $T$ &
Params & CER (\%)$\downarrow$ & WER (\%)$\downarrow$ \\
\midrule
CNN+BLSTM$^\star$~\citep{puigcerver2017mdlstm}
& ANN-CTC & No & CTC & -- & 9.3M & 5.8 & 18.4 \\

CRNN$^\star$~\citep{bluche2017gated}
& ANN-CTC & No & CTC & -- & 18.2M & 3.8 & 12.9 \\

GFCN$^\star$~\citep{coquenet2020gfcn}
& ANN-CTC & No & CTC & -- & 1.4M & 5.2 & 18.5 \\

OrigamiNet-24$^\star$~\citep{yousef2020origaminet}
& ANN-CTC & No & CTC & -- & 115.3M & 3.0 & 11.0 \\

ViT$^\star$~\citep{dosovitskiy2021vit,li2025htrvt}
& ANN-CTC & No & CTC & -- & 37.0M & 6.1 & 19.1 \\

HTR-VT~\citep{li2025htrvt}
& ANN-CTC & No & CTC & -- & 53.5M & 2.8 & 7.4 \\

HTR-ConvText~\citep{truc2025htrconvtext}
& ANN-CTC & No & CTC & -- & 65.9M & 2.7 & \textbf{7.0} \\

TrOCR$^\star$~\citep{li2023trocr}
& Enc-Dec & Yes & AR & -- & 385.0M & 3.6 & 11.6 \\

Spike-HTR~\citep{liang2026spikehtr}
& Spike-CTC & No & Greedy & 2 & 76.7M & \textbf{2.5} & 9.4 \\
\midrule
NeuroInk
& Spike-CTC & No & Greedy & 2 & 64.1M & 2.6 & 9.1 \\
\bottomrule
\end{tabular}
\vspace{-6pt}
\end{table}

Table~\ref{tab:neuroink_val_test_summary} summarizes NeuroInk validation
and test performance on LAM, READ2016, and IAM under the same greedy-CTC
evaluation protocol. The datasets differ in scale, language, and character
inventory, providing a compact view of how the same model behaves across
line-level HTR settings. NeuroInk reports 2.6\% test CER on LAM. On READ2016 and IAM, NeuroInk attains test CERs of 4.2\% and 5.6\%, respectively. The controlled component analysis follows in Section~\ref{sec:ablations}. NeuroInk achieves competitive LAM test CER, while controls in Appendix~\ref{app:temporalization_controls} (no-delta CER: 2.534\%; full: 2.361\%) and ablations in Section~\ref{sec:ablations} probe how temporal evidence, supervision design,
and width-wise association affect recognition.

\begin{table*}[ht]
\centering
\caption{
NeuroInk validation and test results under the unified greedy-CTC protocol. CER and WER are percentages; Charset excludes the CTC blank class.
}
\label{tab:neuroink_val_test_summary}
\setlength{\tabcolsep}{3.2pt}
\renewcommand{\arraystretch}{1.06}
\small
\begin{tabular}{@{}lrrrcc cc cc@{}}
\toprule
\multirow{2}{*}{Dataset} &
\multicolumn{3}{c}{Split size} &
\multirow{2}{*}{Language} &
\multirow{2}{*}{Charset} &
\multicolumn{2}{c}{Validation} &
\multicolumn{2}{c}{Test} \\
\cmidrule(lr){2-4}\cmidrule(lr){7-8}\cmidrule(l){9-10}
& Train & Val & Test
& &
& CER$\downarrow$ & WER$\downarrow$
& CER$\downarrow$ & WER$\downarrow$ \\
\midrule
LAM      & 19,830 & 2,470 & 3,523 & Italian & 89 & 2.4 & 8.7  & 2.6 & 9.1  \\
READ2016 &  8,349 & 1,040 & 1,138 & German  & 89 & 4.4 & 21.6 & 4.2 & 20.3 \\
IAM      &  6,482 &   976 & 2,915 & English & 79 & 3.7 & 16.2 & 5.6 & 19.8 \\
\bottomrule
\end{tabular}
\end{table*}

\subsection{Supervision and Association Ablations}
\label{sec:ablations}

We conduct controlled ablations on READ2016 to examine the supervision design of the intermediate CTC branch, and the capacity and context scale of the sequence-axis association pathway. Except for the component being ablated, all variants use the same retinal ink-evidence transducer, spiking visual backbone, $64\times512$ input resolution, $T=2$, hidden width $768$, and greedy CTC decoding.

\begin{table}[!htbp]
\centering
\caption{
READ2016 ablations: (a) intermediate supervision and temporal readout; (b) sequence association. CER, WER, and LAcc. (line accuracy) are percentages; $\Delta$ gives the CER change in percentage points from the corresponding Baseline. SKL denotes symmetric KL consistency.
}
\label{tab:read_ablations}
\setlength{\tabcolsep}{2.6pt}
\renewcommand{\arraystretch}{1.04}
\small
\begin{tabular}{@{}lrrrr@{\hspace{12pt}}lrrrr@{}}
\toprule
\multicolumn{5}{c}{\textbf{(a) Supervision and readout}} &
\multicolumn{5}{c}{\textbf{(b) Association pathway}} \\
\cmidrule(lr){1-5}\cmidrule(l){6-10}
Variant & CER$\downarrow$ & $\Delta\,\mathrm{(pp)}\downarrow$ & WER$\downarrow$ & LAcc.$\uparrow$ &
Variant & CER$\downarrow$ & $\Delta\,\mathrm{(pp)}\downarrow$ & WER$\downarrow$ & LAcc.$\uparrow$ \\
\midrule
Baseline
& 4.463 & 0.000 & 22.23 & 47.88
& Baseline
& \textbf{4.463} & \textbf{0.000} & \textbf{22.23} & \textbf{47.88} \\

Weak aux.
& 4.458 & -0.005 & 22.32 & 47.50
& 7-block dual-assoc.
& 4.531 & +0.068 & 22.41 & 47.50 \\

Aux. + SKL
& \textbf{4.380} & \textbf{-0.083} & \textbf{21.56} & \textbf{49.81}
& 7-block late-global
& 4.536 & +0.073 & 22.20 & 46.83 \\

Channel-gated
& 4.492 & +0.029 & 22.16 & 48.27
& Large trace
& 4.681 & +0.218 & 22.65 & 47.31 \\

Dense trace
& 4.477 & +0.014 & 22.01 & 48.27
& Horiz. $k=47$
& 4.672 & +0.209 & 23.26 & 45.87 \\
\bottomrule
\end{tabular}
\end{table}

In Table~\ref{tab:read_ablations}~(a), the auxiliary CTC variant with symmetric posterior consistency gives the best result among the tested supervision settings. Aux.~+~SKL reduces CER from $4.463\%$ to $4.380\%$, reduces WER from $22.23\%$ to $21.56\%$, and raises line accuracy from $47.88\%$ to $49.81\%$. In contrast, weakening the auxiliary signal changes CER only marginally, and the channel-gated or dense-trace temporal readouts do not improve CER in this READ2016 setting. We therefore use auxiliary CTC with symmetric KL consistency in the final configuration.

Table~\ref{tab:read_ablations}~(b) tests the effect of increasing association depth, trace capacity, or horizontal context width. The six-block Base setting remains best in CER: both seven-block layouts degrade recognition, while increasing trace capacity or the horizontal kernel size causes larger CER increases. These results suggest that, for the tested READ2016 configuration, balanced heterogeneous context is preferable to simply adding association capacity. 

\subsection{Qualitative and Error Analysis}
\label{sec:qualitative_results}

\begin{figure}[t]
\centering
\includegraphics[width=\linewidth]{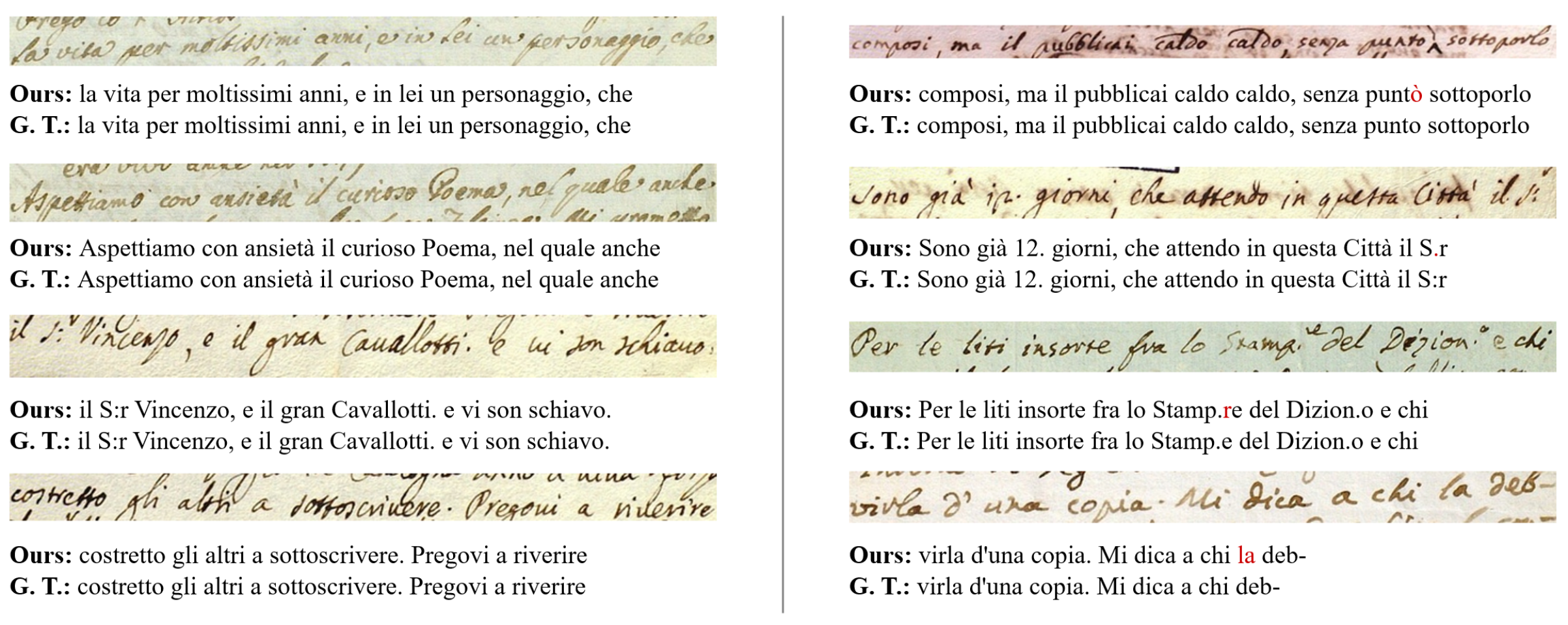}
\caption{
LAM qualitative examples. Red spans indicate character-level mismatches, with residual errors mainly appearing around placeholders, diacritics, punctuation, and word boundaries.
}
\label{fig:qualitative_lam}
\end{figure}

Fig.~\ref{fig:qualitative_lam} highlights the main residual failure modes on LAM. The errors are not uniformly distributed across ordinary handwriting, but concentrate around transcription placeholders, diacritics, punctuation, abbreviation separators, and word-boundary decisions. This pattern is consistent with residual sensitivity to rare transcription markers, diacritics, and boundary-sensitive symbols, rather than broad failure on visually regular handwriting.

\begin{wraptable}{r}{0.4\linewidth}
\vspace{-13pt}
\centering
\caption{
Residual concentration around the placeholder ``\#''.
}
\label{tab:lam_residual_concentration}
\setlength{\tabcolsep}{3.2pt}
\renewcommand{\arraystretch}{1.05}
\small
\begin{tabular}{lccc}
\toprule
Subset & Lines & CER & Edit share \\
\midrule
Without ``\#'' & 2,322 & 1.72\% & 68.45\% \\
With ``\#'' & 148 & 13.16\% & 31.55\% \\
\bottomrule
\end{tabular}
\vspace{-8pt}
\end{wraptable}

Table~\ref{tab:lam_residual_concentration} quantifies this concentration: lines containing the placeholder ``\#'' form only 5.99\% of the validation set but contribute 31.55\% of all character edits. In these cases, NeuroInk often replaces the placeholder with contextually plausible non-placeholder characters, which suggests a residual tension between contextual completion and literal preservation of transcription markers.

The remaining errors mainly involve local mark ambiguity and boundary-sensitive decisions. Local ambiguities include visually similar letter shapes and diacritic variants, especially between plain and accented vowels. Boundary errors appear around punctuation, abbreviation separators, apostrophes, and spaces, where a single insertion or deletion can produce a disproportionately large word-level penalty. Thus, the residual error profile is structured: lines without placeholder markers have substantially lower CER, while the remaining failures are concentrated in historical-transcription edge cases requiring stricter preservation of placeholders, diacritics, punctuation, and word boundaries.

\subsection{Energy and Spiking Activity}
\label{sec:energy_analysis}

We estimate operation-level energy with the proxy commonly used in SNN analyses, where a multiply-and-accumulate operation is assigned 4.6 pJ and an accumulate operation is assigned 0.9 pJ~\citep{horowitz2014computing}. This proxy gives a theoretical operation-count estimate; memory traffic, sparse scheduling overhead, and hardware utilization are not modeled. We follow the accounting convention used in recent spiking Transformer analyses: weighted computations before spike generation are counted as dense multiply-and-accumulate operations, whereas post-encoding weighted computations driven by spike activations are counted as firing-rate-weighted synaptic operations~\citep{zhou2023spikformer,zhou2024qkformer,zhou2026spikingformer}. Because NeuroInk also contains continuous retinal modulation, relay gating, height readout, and sequence aggregation, these non-spiking functional cores are kept under dense operation accounting. Appendix~\ref{app:energy_diagnostics} provides the full formulas and reports sensitivity under both idealized and stricter accounting protocols.

\begin{wraptable}{r}{0.47\linewidth}
\vspace{-19pt}
\centering
\caption{
Spike firing rates in NeuroInk blocks, averaged over measured spiking modules.
}
\label{tab:neuroink_firing_rates}
\setlength{\tabcolsep}{3.0pt}
\renewcommand{\arraystretch}{1.04}
\small
\begin{tabular}{@{}llccc@{}}
\toprule
\multicolumn{2}{c}{Block} & Mean & $t_0$ & $t_1$ \\
\midrule
\multirow{4}{*}{Encoder}
& Stem  & 0.0857 & 0.0776 & 0.0939 \\
& Stage 1 & 0.0867 & 0.0656 & 0.1078 \\
& Stage 2 & 0.0740 & 0.0603 & 0.0877 \\
& Stage 3 & 0.0679 & 0.0580 & 0.0779 \\
\midrule
Mixer
& Association & 0.1157 & 0.0993 & 0.1321 \\
\midrule
\multicolumn{2}{l}{Average}
& 0.0937 & -- & -- \\
\bottomrule
\end{tabular}
\vspace{-8pt}
\end{wraptable}

On 500 validation line images from LAM resized to $64 \times 512$, NeuroInk is estimated at 28.39 mJ per image, corresponding to a 29.52$\times$ lower operation-level energy and a 96.61\% reduction relative to the dense reference. Table~\ref{tab:neuroink_firing_rates} reports the block-wise firing rates measured on the same checkpoint and image subset. The second simulation step is consistently more active across both the visual encoder and the sequence mixer, consistent with the boundary-biased second gate producing denser post-relay activity.  Appendix~\ref{app:energy_diagnostics} contrasts this main estimate with a weight-only lower bound and a stricter hybrid estimate that assigns accumulate costs only to operators with recorded binary-spike inputs.

\section{Conclusion}

This work frames offline handwritten text recognition with spiking models as evidence temporalization rather than repeated simulation. NeuroInk instantiates this view by converting each static text-line image into a short ink-evidence sequence, where early activity emphasizes stroke support and later activity emphasizes boundary-sensitive details. The resulting temporal evidence drives a spike-oriented hybrid recognizer whose columnar representations are optimized with CTC for monotonic line transcription. Experiments show that a two-step retinomorphic evidence sequence can support competitive recognition on historical handwriting, while firing-rate measurements and operation-level estimates quantify the activity sparsity of the main spike-oriented pathway under the stated accounting protocols. The LAM controls favor the full retinal-gating design over repeated static input and removal of positive gate-delta modulation. On LAM validation, placeholder-bearing lines contribute a disproportionate share of character edits, while selected examples show additional ambiguity in local marks and word boundaries. Overall, NeuroInk supports task-relevant evidence temporalization with positive gate-delta modulation for two-step spiking handwriting recognition.

\section{Acknowledgement}

This work was partly supported by Ningbo Key R\&D Program (2025Z047) and Ningbo Major Application Demonstration Program (2025Z199).

\bibliographystyle{unsrt}
{\setlength{\bibsep}{0pt}\bibliography{references}}

\newpage

\appendix

\section{Additional Method Details}
\label{app:method_details}

This appendix provides the architectural and optimization details omitted from
the main text for compactness. We first summarize the reported NeuroInk
configuration, then describe the tensor resolutions, spike-state accounting
boundary, association mixers, auxiliary losses, and CTC lattice visualization.

\subsection{Concrete Model Instantiation}
\label{app:concrete_instantiation}

Table~\ref{tab:neuroink_instantiation} summarizes the reported NeuroInk configuration. The model operates on line images resized to $64\times512$ and uses a two-step spiking horizon. The retinomorphic transducer emits an ordered pair of ink-evidence gates: the first step uses lower-threshold stroke-support evidence, while the second step increases boundary selectivity for narrow gaps, thin contours, diacritics, and stroke endings. Gates are represented with an eight-level quantized code, and gradients through the quantizer are approximated by a straight-through estimator during training.

\begin{table}[ht]
\centering
\caption{Implementation configuration of the NeuroInk model used in the reported experiments.}
\label{tab:neuroink_instantiation}
\setlength{\tabcolsep}{4.2pt}
\renewcommand{\arraystretch}{1.08}
\small
\resizebox{\linewidth}{!}{%
\begin{tabular}{ll}
\toprule
Component & Setting \\
\midrule
Input resolution & $64\times512$ \\
Spiking horizon & $T=2$ \\
Retinal gate levels & $L=8$ \\
Retinal gate mode & quantized gate with STE \\
Retinal schedule & low-threshold support gate followed by boundary-biased gate \\
Retinal threshold schedule & $\tau_t\in[0.12,0.56]$ with exponent $0.90$ \\
Retinal sharpness schedule & base slope $5.2$ with decay coefficient $0.18$ \\
Time-varying boundary fusion & sigmoid schedule with bias $-0.32$ and slope $2.4$ \\
Relay tonic scale & $c_{\mathrm{tonic}}=0.62$ \\
Relay phasic scale & $c_{\mathrm{phasic}}=0.38$ \\
Relay gate / delta weights & $w_g=0.65$, $w_{\Delta}=0.35$ \\
Spiking neuron & adaptive GLIF with channel-wise parameters \\
Surrogate slope & $4.0$ \\
Visual channels & $192$, $384$, $768$ \\
Visual depths & $1$, $1$, $5$ \\
High-frequency stem residual & enabled, initial scale $0.05$ \\
Dual-resolution fusion & enabled, initial scale $0.20$ \\
Columnar readout & attention-gated height pooling with max-pooling correction \\
Width positional encoding & depthwise convolutional positional encoding, kernel $7$ \\
CTC sequence length & $W'=128$ \\
Association depth / heads & $6$ modules / $12$ heads \\
Association MLP ratio & $2.4$ \\
Association layout & Global--Associative Context--Selective Trace--Horizontal--Selective Trace--Global \\
Selective trace setting & state ratio $1.25$, synapse kernel $9$ \\
Horizontal context setting & kernel $31$, expansion ratio $1.8$ \\
Main temporal readout & weighted-gated readout \\
Auxiliary temporal readout & mean temporal aggregation \\
Auxiliary losses & auxiliary CTC ($0.20$) and symmetric KL consistency loss ($0.05$) \\
Dropout / stochastic depth & $0.10$ / $0.20$ \\
\bottomrule
\end{tabular}%
}
\end{table}

The base retinal evidence extractor is deterministic and parameter-free. It converts the input to grayscale, rescales intensities to a normalized range, estimates a local bright envelope for background flattening, and constructs complementary intensity- and boundary-based ink evidence maps. Sobel edge magnitude and multi-scale edge estimates provide boundary evidence, while stroke support, edge consistency, density-based filtering, and halo suppression are used to reduce isolated paper texture and scanning artifacts. The temporal gate schedule uses fixed base thresholds and slopes, with lightweight scalar calibration applied to gate sharpness. The receptive-field stem remains continuous before the first spike-state conversion, avoiding premature binarization of weak ink evidence. After retinal relay, the visual and association blocks operate on multi-step feature states through spike-oriented synaptic operators. NeuroInk is therefore a spike-oriented hybrid OCR architecture: deterministic evidence extraction, compact aggregation, normalization, temporal readout, and final classification remain dense, whereas weighted operators in the post-relay visual and width-wise recognition pathways are organized around multi-step spike-valued states.

\subsection{Tensor Resolutions and Operator Boundary}
\label{app:tensor_shapes_operator_boundary}

Table~\ref{tab:neuroink_tensor_shapes} reports tensor resolutions for an input line resized to $64\times512$. Let $\mathcal{V}$ denote the dataset-specific target character inventory together with the CTC blank class. The width axis is downsampled by a factor of four while preserving writing order, resulting in a main-branch CTC sequence length of $128$ in the reported fixed-resolution setting.

\begin{table}[t]
\centering
\caption{
Tensor resolutions for a $64\times512$ input line.
The batch dimension is omitted, and $T$ is shown where applicable.
}
\label{tab:neuroink_tensor_shapes}
\setlength{\tabcolsep}{4.2pt}
\renewcommand{\arraystretch}{1.06}
\small
\begin{tabular}{@{}lll@{}}
\toprule
Stage & Tensor shape & Role \\
\midrule
Input image & $3\times64\times512$ & line image \\
Retinal gates & $T\times1\times64\times512$ & ink-evidence gates \\
Stem & $192\times64\times512$ & low-level features \\
Relay currents & $T\times192\times64\times512$ & gate-modulated currents \\
Post-relay spiking & $T\times192\times64\times512$ & spike-state conversion \\
Stage 1 & $T\times192\times64\times512$ & high-resolution state \\
Stage 2 & $T\times384\times32\times256$ & intermediate state \\
Stage 3 & $T\times768\times16\times128$ & final 2D state \\
Columnar readout & $T\times768\times128$ & width sequence \\
Positional encoding & $T\times768\times128$ & width-axis encoding \\
Association & $T\times768\times128$ & sequence propagation \\
Temporal readout & $768\times128$ & aggregation over $T$ \\
CTC logits & $128\times|\mathcal{V}|$ & CTC class logits \\
\bottomrule
\end{tabular}
\vspace{-6pt}
\end{table}

For conservative M3 operation-level accounting, we distinguish spike-mediated weighted operators from dense components. The retinal evidence extractor, receptive-field stem, relay scaling, normalization layers, residual dense traces, height aggregation, temporal readout, and final classifier are treated as dense MAC-equivalent computation. Activity-dependent AC/SOP accounting is applied only to weighted post-relay visual and width-wise synaptic branches whose recorded presynaptic activations are binary spike-valued multi-step states. When a hybrid synaptic operator contains both a spike branch and a residual dense trace, the spike branch is activity-weighted while the trace remains dense. This boundary reflects the hybrid nature of NeuroInk rather than treating it as a fully event-driven system.

Adaptive GLIF parameters are constrained to valid numerical domains. The membrane time constant is initialized with $\tau_{\mathrm{m}}=2.0$, while threshold, reset strength, and input gain are initialized to $1.0$. The surrogate slope is $\alpha_{\mathrm{sg}}=4.0$, and membrane states are reset at the beginning of each forward sequence. The sigmoid surrogate used for backpropagation is

\begin{equation}
\frac{\partial \mathbf{S}_t}{\partial \mathbf{U}_t}
\approx
\alpha_{\mathrm{sg}}\,p_t(1-p_t),
\qquad
p_t=\sigma\!\left(\alpha_{\mathrm{sg}}(\mathbf{U}_t-\vartheta)\right).
\label{eq:app_surrogate}
\end{equation}

The auxiliary branch uses the intermediate visual stage and applies an analogous columnar readout. It then aggregates over time and aligns the auxiliary width length to the main CTC length before computing posterior consistency.

\subsection{Association Mixer Details and Loss Constants}
\label{app:association_optimization}

The main text defines the common residual template for association modules and the selective trace mixer. Table~\ref{tab:association_layout} reports the six-module association layout used in the reported configuration.

\begin{table}[t]
\centering
\caption{Width-wise association layout in NeuroInk.}
\label{tab:association_layout}
\setlength{\tabcolsep}{5.0pt}
\renewcommand{\arraystretch}{1.06}
\small
\begin{tabular}{@{}cll@{}}
\toprule
Index & Module & Function \\
\midrule
1 & Global & linear sequence integration \\
2 & Associative Context & token-gated global aggregation \\
3 & Selective Trace & bidirectional gated propagation \\
4 & Horizontal & large-kernel horizontal context \\
5 & Selective Trace & gated propagation across gaps \\
6 & Global & sequence-wide integration before readout \\
\bottomrule
\end{tabular}
\vspace{-6pt}
\end{table}

The global mixer performs linear sequence integration using the positive feature map $\phi(\cdot)=\operatorname{ELU}(\cdot)+1$:
\begin{equation}
\mathcal{M}_{\mathrm{glob}}(\mathbf{H})_w
=
\frac{
\phi(\mathbf{Q}_w)^{\top}
\sum_{u=1}^{W'}\phi(\mathbf{K}_u)\mathbf{V}_u^{\top}
}{
\epsilon+
\phi(\mathbf{Q}_w)^{\top}
\sum_{u=1}^{W'}\phi(\mathbf{K}_u)
}.
\label{eq:app_global_mixer}
\end{equation}
This provides sequence-wide context without materializing a dense width-by-width attention matrix; head and channel indices are omitted for compactness.

The associative context mixer scores tokens, pools a global context vector, and redistributes it through position-dependent gates:
\begin{gather}
\alpha_w
=
\operatorname{Softmax}_{w}\!\left(
\frac{\langle\mathbf{Q}_w,\mathbf{K}_w\rangle}{\sqrt{d}}
\right),
\qquad
\mathbf{c}
=
\sum_{w=1}^{W'}\alpha_w\mathbf{V}_w,
\label{eq:app_assoc_context}
\\[2pt]
\mathcal{M}_{\mathrm{assoc}}(\mathbf{H})_w
=
\boldsymbol{\gamma}_w\odot\mathbf{c},
\label{eq:app_assoc_gate}
\end{gather}
where $\boldsymbol{\gamma}_w$ is a position-dependent gate predicted from the input sequence. The horizontal mixer is implemented as a large-kernel depthwise operator along the width axis, followed by pointwise projection and gating. Its role is to model local-to-mid-range handwriting continuity along the width axis.

For posterior consistency, the main and auxiliary logits are aligned to the same sequence length and converted to temperature-scaled posterior distributions over the CTC class dimension. With temperature $\tau_{\mathrm{kl}}$, the symmetric KL term is
\begin{gather}
\mathbf{p}
=
\operatorname{Softmax}(\mathbf{L}/\tau_{\mathrm{kl}}),
\qquad
\mathbf{q}
=
\operatorname{Softmax}(\mathbf{L}^{\mathrm{aux}}/\tau_{\mathrm{kl}}),
\label{eq:app_skl_posteriors}
\\[2pt]
\mathcal{D}_{\mathrm{SKL}}(\mathbf{L},\mathbf{L}^{\mathrm{aux}})
=
\frac{\tau_{\mathrm{kl}}^{2}}{2}
\left[
\operatorname{KL}(\mathbf{p}\,\|\,\mathbf{q})
+
\operatorname{KL}(\mathbf{q}\,\|\,\mathbf{p})
\right].
\label{eq:app_skl_loss}
\end{gather}
In the reported instantiation, $\tau_{\mathrm{kl}}=1.0$. The fixed-weight objective is
\begin{equation}
\mathcal{L}
=
\mathcal{L}_{\mathrm{CTC}}(\mathbf{L},\mathbf{y})
+
0.20\,\mathcal{L}_{\mathrm{CTC}}(\mathbf{L}^{\mathrm{aux}},\mathbf{y})
+
0.05\,\mathcal{D}_{\mathrm{SKL}}(\mathbf{L},\mathbf{L}^{\mathrm{aux}}).
\label{eq:app_total_loss}
\end{equation}
The auxiliary CTC term provides a shorter supervision path to mid-level visual features. Because the KL term is symmetric, neither branch is treated as a fixed teacher. During inference, only the main CTC logits are decoded with greedy CTC collapse and no external language model.

\subsection{Full-Line CTC Probability Lattice}
\label{app:full_line_ctc_lattice}

\begin{figure}[t]
\centering
\includegraphics[width=\linewidth]{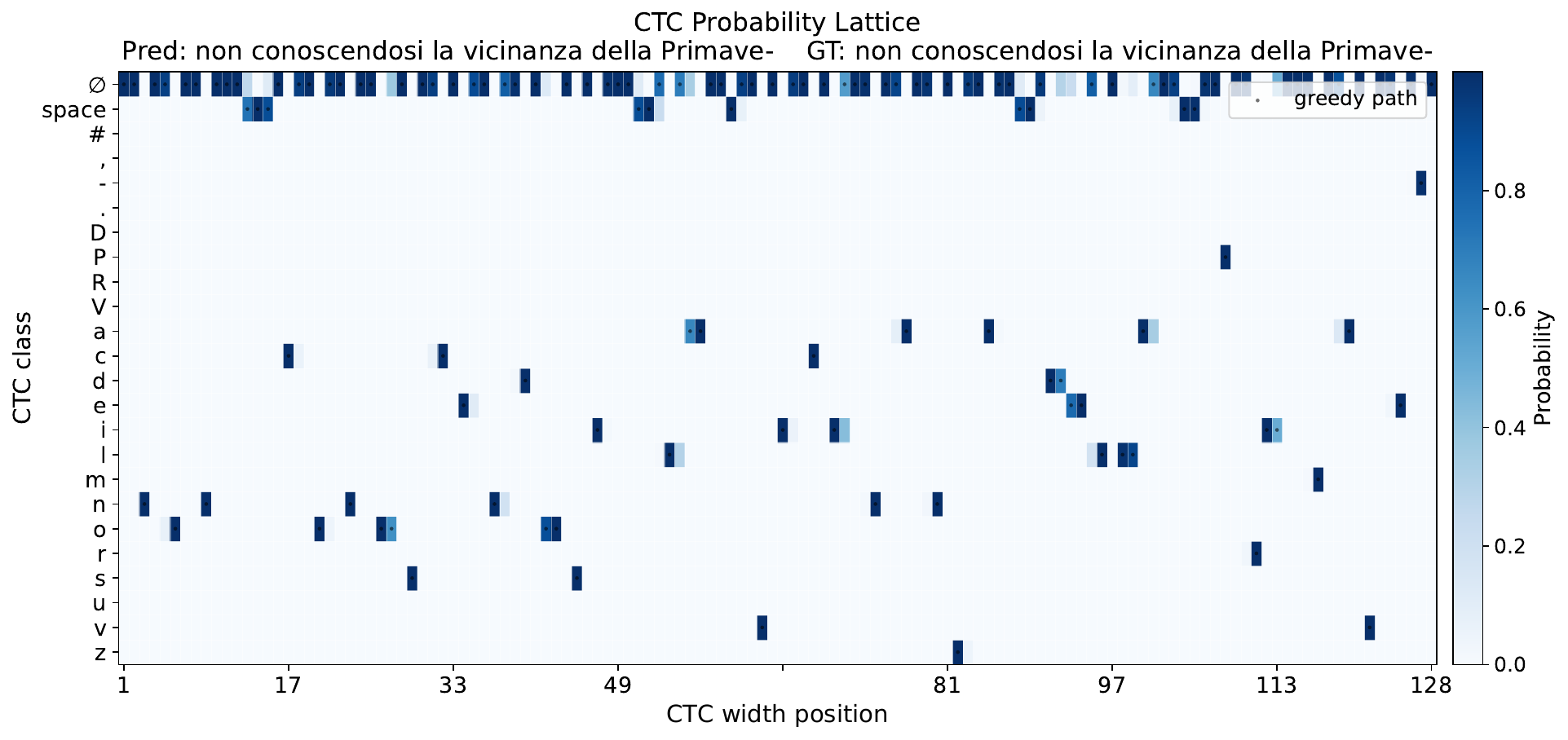}
\caption{
Full-line CTC probability lattice for a correctly recognized LAM validation line.
The horizontal axis indexes CTC width positions, and the vertical axis lists the displayed CTC classes.
Darker cells indicate higher predicted probabilities, and black dots denote the greedy CTC path.
Most positions have high blank probability, whereas non-blank emissions appear as localized peaks.
Applying CTC collapse to the greedy path yields ``non conoscendosi la vicinanza della Primave-'', matching the corresponding ground-truth transcription, including the line-ending hyphen, in this example.
}
\label{fig:appendix_full_ctc_lattice}
\end{figure}

To further interpret the CTC readout, Fig.~\ref{fig:appendix_full_ctc_lattice} visualizes the complete width-axis CTC probability lattice for a correctly recognized validation line from LAM. The CTC head produces logits over $|\mathcal{V}|$ classes at each of the $128$ width positions. For readability, the figure displays the blank token and a subset of classes that occur in the target transcription, occur in the predicted transcription, or attain high probability at one or more width positions. The visualization is a posterior lattice from the CTC head, not an attention map or an autoregressive decoding trace.

The lattice illustrates the sparse monotonic alignment pattern expected from CTC decoding. High blank probabilities occupy most width positions because the blank symbol accounts for background regions and transitions between character emissions. Non-blank classes, including letters, word-space symbols, and the final hyphen, appear as localized peaks along the writing direction. The greedy CTC path $\pi$ is converted to a line transcription by
\begin{equation}
\mathcal{B}(\pi)
=
\operatorname{RemoveBlank}\!\left(\operatorname{MergeRepeats}(\pi)\right).
\label{eq:app_ctc_collapse}
\end{equation}
The displayed recognition result is therefore obtained by monotonic CTC collapsing of width-step posterior distributions, without autoregressive decoding or external language-model correction.

\section{Additional Experiments}
\label{app:additional_experiments}

This appendix provides the experimental protocol, dataset handling rules, optimization settings, reported ablation definitions, and mechanism visualizations that support the main experiments. Energy accounting is reported separately in Appendix~\ref{app:energy_diagnostics}.

\subsection{Experimental Protocol}
\label{app:experimental_protocol}

READ2016, LAM, and IAM are evaluated at the line level. NeuroInk and all protocol-matched ablations use the same split, image preprocessing, character inventory construction, label normalization, and greedy CTC decoding rule within each dataset. When official training, validation, and test splits are available, we follow them. When a dataset requires a fixed custom split under our line-recognition protocol, the same split files are used for all protocol-matched NeuroInk variants.

Each line image is resized to height $64$ while preserving aspect ratio and padded to a maximum width of $512$. Samples exceeding the maximum resized width or violating the downsampled CTC length constraint are removed by a deterministic filtering rule before training and evaluation. The CTC input length is derived from the valid resized width after convolutional downsampling, and strict length checking is applied to avoid invalid target sequences. Predictions and references are normalized with the same Unicode normalization, character filtering, and whitespace-collapsing rules before metric computation.

Table~\ref{tab:dataset_split_summary} reports the final line counts used by the unified greedy-CTC protocol. The charset column counts target characters before adding the CTC blank symbol.

\begin{table}[t]
\centering
\caption{Dataset split summary used in the reported NeuroInk experiments. Charset excludes the CTC blank class.}
\label{tab:dataset_split_summary}
\setlength{\tabcolsep}{5.0pt}
\small
\begin{tabular}{lrrrcc}
\toprule
Dataset & Train & Val & Test & Language & Charset \\
\midrule
LAM      & 19,830 & 2,470 & 3,523 & Italian & 89 \\
READ2016 &  8,349 & 1,040 & 1,138 & German  & 89 \\
IAM      &  6,482 &   976 & 2,915 & English & 79 \\
\bottomrule
\end{tabular}
\end{table}

For LAM, the character inventory contains 89 target symbols, and the CTC output space contains 90 classes after adding the blank symbol. Text normalization uses NFKC normalization, whitespace collapsing, and removal of the marker ``\texttt{\textbackslash not}'' from normalized labels. The same principle is applied to READ2016 and IAM with dataset-specific character inventories.

Character error rate and word error rate are computed from edit distance:
\begin{equation}
\mathrm{CER} =
\frac{S_c + D_c + I_c}{N_c},
\qquad
\mathrm{WER} =
\frac{S_w + D_w + I_w}{N_w},
\end{equation}
where $S$, $D$, and $I$ denote substitutions, deletions, and insertions, and $N$ denotes the number of reference characters or words. WER is computed after the same normalization pipeline as CER, using whitespace-delimited word tokens.

\begin{wraptable}{r}{0.48\linewidth}
\vspace{-12pt}
\centering
\caption{Default NeuroInk settings.}
\label{tab:appendix_default_settings}
\setlength{\tabcolsep}{5.2pt}
\renewcommand{\arraystretch}{1.06}
\footnotesize
\begin{tabular}{lc}
\toprule
Item & Setting \\
\midrule
Input resolution & $64 \times 512$ \\
Simulation steps & 2 \\
Hidden width & 768 \\
Visual depths & $(1,1,5)$ \\
Visual channels & $(192,384,768)$ \\
Association depth & 6 \\
Association layout & G/A/T/H/T/G \\
Parameters & 64.05M \\
Objective & CTC + aux. CTC + KL \\
Decoder & Greedy CTC \\
Precision & mixed precision (fp16) \\
\bottomrule
\end{tabular}
\vspace{-8pt}
\end{wraptable}

Table~\ref{tab:appendix_default_settings} summarizes the default architectural and evaluation settings. The association layout abbreviates global, associative-context, selective-trace, horizontal-context, selective-trace, and global sequence circuits. The retinal front-end uses two simulation steps, an 8-level straight-through retinal gate, time-varying intensity/edge fusion, multi-scale edge evidence, edge-consistency filtering, and speckle suppression. The thalamic relay uses tonic and phasic current scales of 0.62 and 0.38, respectively, followed by post-relay spiking before the two-dimensional visual pathway.

Training uses AdamW, cosine learning-rate decay, linear warmup, gradient clipping, automatic mixed precision (AMP), and an exponential moving average (EMA) of model weights. Auxiliary CTC supervision is attached to the mid-level visual stage, and a symmetric KL consistency term aligns the auxiliary and main CTC distributions. Table~\ref{tab:training_settings} reports the optimization settings used for the LAM configuration; dataset-specific runs use the same decoding and model-selection protocol unless otherwise specified.

\begin{table}[!htbp]
\centering
\caption{Training settings used for the reported LAM NeuroInk configuration.}
\label{tab:training_settings}
\begingroup
\setlength{\tabcolsep}{3.5pt}
\renewcommand{\arraystretch}{1.05}
\small
\begin{tabular}{@{}lr@{\hspace{1.3em}}lr@{}}
\toprule
\multicolumn{2}{c}{Optimization and scheduling} &
\multicolumn{2}{c}{Regularization and runtime} \\
\cmidrule(lr){1-2}\cmidrule(l){3-4}
Optimizer & AdamW & Precision & Native AMP, fp16 \\
Learning rate & $3.0 \times 10^{-4}$ & TensorFloat-32 & Enabled \\
Minimum learning rate & $5.0 \times 10^{-7}$ & Dropout & 0.10 \\
Warmup learning rate & $8.0 \times 10^{-6}$ & Stochastic depth & 0.20 \\
Weight decay & 0.05 & Auxiliary CTC weight & 0.20 \\
Schedule & Cosine decay & Consistency KL weight & 0.05 \\
Warmup & 10 epochs & Consistency KL temperature & 1.0 \\
Epochs & 125 & Consistency KL type & Symmetric \\
Batch size & 14 & Seed & 340 \\
Validation batch size & 24 & Workers & 8 \\
Gradient clipping & 1.0, norm mode & GPU & NVIDIA RTX 6000D \\
EMA & Enabled &  &  \\
\bottomrule
\end{tabular}
\endgroup
\end{table}

Training-time augmentation includes affine perturbation with probability 0.15, maximum rotation 2.5 degrees, translation ratio 0.015, and shear 2.5 degrees. Stroke perturbation, sharpening, additive noise, and width stretching are applied with probabilities 0.25, 0.10, 0.20, and 0.30, respectively. Width stretching samples a scale between 0.7 and 1.3. These augmentations are applied only during training; validation and test evaluation use deterministic resizing, padding, normalization, and greedy CTC decoding. Span masking is disabled in the reported configuration. Model selection is based on validation CER. EMA and non-EMA weights are evaluated under the same greedy CTC decoder, and the selected validation model is then used for the corresponding test-set evaluation.

\subsection{Reported Ablation Details}
\label{app:baseline_ablation_details}

The controlled ablations in Table~\ref{tab:read_ablations} use READ2016 and retain the same target data, image resolution, label normalization, character inventory, and greedy CTC decoding protocol. READ2016 is used for component analysis because it retains a degraded historical-document setting while making repeated controlled runs more tractable than LAM. Each ablation modifies only the component named in the table. The two panels use the same local reference row to keep the supervision and association comparisons interpretable; consequently, the association-pathway deltas isolate capacity and context-scale changes before adding the Aux.~+~SKL improvement selected for the final configuration.

The supervision ablations vary the intermediate CTC branch and temporal aggregation strategy. The weak-auxiliary variant reduces the influence of intermediate supervision, whereas Aux.~+~SKL uses the reported auxiliary CTC weight and symmetric posterior consistency. The channel-gated temporal readout variant replaces the reported weighted-gated population readout with channel-wise gating, and the dense-trace readout variant increases the dense temporal trace used during readout. These variants probe whether the observed recognition changes are associated with stronger mid-level supervision, temporal aggregation design, or dense temporal bypassing.

The association-pathway ablations vary sequence-axis capacity and context scale after columnar readout. The reported base layout uses six modules arranged as Global--Associative Context--Selective Trace--Horizontal--Selective Trace--Global. The seven-block dual-association and late-global variants add association capacity at different positions in the width-wise stack. The large-trace variant increases selective trace capacity, and the wide-horizontal variant enlarges the horizontal-context pathway. These variants probe whether CTC-axis recognition favors balanced heterogeneous context, larger memory traces, or broader horizontal smoothing under the local READ2016 reference setting.

For all ablations, validation and test metrics are computed with the same CER/WER implementation and greedy CTC collapse. No external language model, lexicon, or beam-search correction is used. Parameter counts are allowed to vary only as induced by the named architectural modification.

\subsection{Temporalization Controls on LAM}
\label{app:temporalization_controls}

Table~\ref{tab:temporalization_ablation_lam} reports controlled variants
designed to assess the contribution of retinal temporalization on the LAM
validation split. All variants use the same NeuroInk backbone, $T=2$, greedy
CTC decoding, and no external language model or lexicon. The variants alter
only the retinal evidence maps, their temporal order, or the positive
gate-delta relay between timesteps. The repeated-frame control preserves the
two-timestep computation while removing input-side retinal temporalization.
The repeated-gate control retains spatial retinal gating but removes
gate-level temporal variation. The intensity-only and boundary-only variants
assess the complementarity of coarse stroke-support cues and boundary-sensitive
cues. The reversed schedule probes sensitivity to evidence ordering, whereas
the relay ablation removes the positive gate-delta term.

\begin{table}[t]
\centering
\caption{
Controlled temporalization variants on the LAM validation split.
All rows use the same backbone, $T=2$, greedy CTC decoding, and no external
language model or lexicon. $\Delta$CER is reported in percentage points
relative to Full NeuroInk.
}
\label{tab:temporalization_ablation_lam}
\setlength{\tabcolsep}{4.0pt}
\renewcommand{\arraystretch}{1.08}
\small
\begin{tabular}{@{}lcccc@{}}
\toprule
Variant & CER (\%)$\downarrow$ & $\Delta$CER (pp)$\downarrow$ & WER (\%)$\downarrow$ & LAcc. (\%)$\uparrow$ \\
\midrule
Repeated static frame, $T=2$ & 2.611 & +0.250 & 9.55 & 61.30 \\
Same gate repeated twice & 2.506 & +0.145 & 9.13 & 62.39 \\
Intensity-only gates & 2.682 & +0.321 & 9.89 & 60.53 \\
Boundary-only gates & 2.831 & +0.470 & 10.54 & 59.07 \\
Reversed temporal schedule & 2.746 & +0.385 & 10.18 & 59.80 \\
No positive gate-delta relay & 2.534 & +0.173 & 9.27 & 62.02 \\
\midrule
Full NeuroInk & \textbf{2.361} & \textbf{0.000} & \textbf{8.66} & \textbf{63.36} \\
\bottomrule
\end{tabular}
\end{table}

The controls indicate that the improvement of Full NeuroInk is not
attributable to the two-timestep computation budget alone. Repeating the
static image performs worse than Full NeuroInk, indicating that executing the
same visual evidence for two timesteps is insufficient to match the full
temporalized input. Repeating the same retinal gate also underperforms the
full model, suggesting that gate-level temporal variation provides useful
information beyond spatial retinal gating alone. The single-source variants
support the complementarity of intensity and boundary cues: using either source
alone increases CER relative to Full NeuroInk, with the larger degradation
observed for boundary-only gating. Reversing the temporal schedule further
degrades recognition, suggesting sensitivity to the order in which coarse and
boundary-sensitive evidence is presented; reversal also changes the gate-delta currents. Removing the positive gate-delta
relay also reduces accuracy, suggesting that explicitly propagating positive
gate changes contributes to the full temporalization design. With $\mathbf{G}_0=\mathbf{0}$, removing the delta term also alters first-step current magnitude; this is a relay ablation, not a current-matched intervention.

\subsection{Mechanism Visualizations and Scope}
\label{app:visualization_scope}

We visualize intermediate activations to inspect how the retinomorphic front-end and relay interface transform a static handwritten line into time-resolved spike evidence. The visualizations are computed from a trained checkpoint and displayed as line-image strips to preserve the handwriting aspect ratio. Unless otherwise stated, each map is normalized only for visualization and is not used as a recognition metric.

\begin{figure}[ht]
\centering
\includegraphics[width=\linewidth]{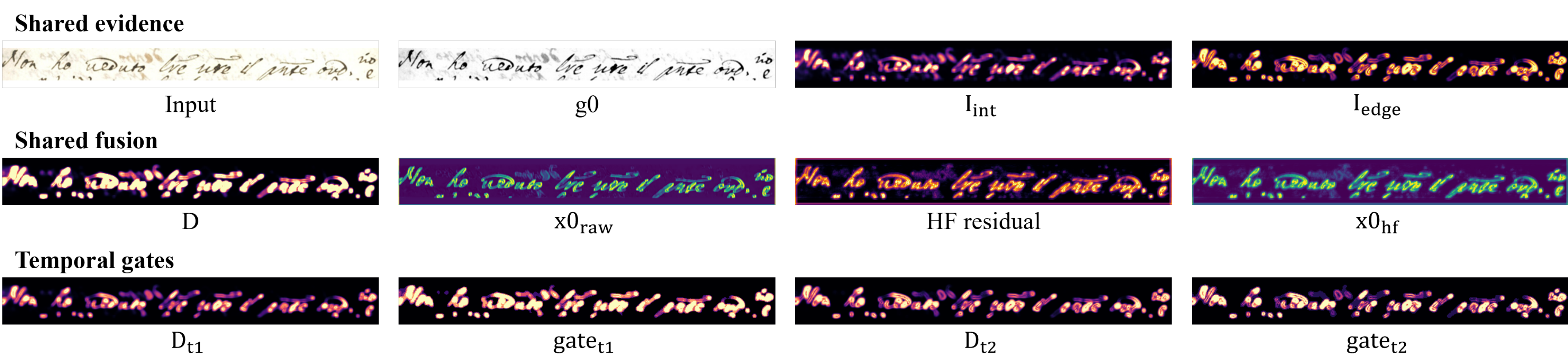}
\caption{
Retinomorphic front-end visualization. The first row shows the input handwritten line, normalized grayscale image, and complementary intensity and edge evidence maps. The second row shows fused ink evidence and the high-frequency-enhanced stem representation. The third row compares temporally allocated evidence and retinal gates at two timesteps. All maps are computed from intermediate activations of the trained model and preserve the original line-image aspect ratio.
}
\label{fig:appendix_retinal}
\end{figure}

Fig.~\ref{fig:appendix_retinal} visualizes the retinomorphic front-end on a held-out handwritten line. The first row shows the input line, the normalized grayscale image, and the complementary intensity and edge evidence maps. The intensity map emphasizes stroke-mass evidence, whereas the edge map emphasizes boundaries and contours. The second row shows fused ink evidence and the high-frequency-enhanced stem representation. The third row compares temporally allocated evidence and retinal gates at the two simulation steps. Under the default $T=2$ configuration, the first step uses a lower evidence threshold and a more intensity-biased fusion, while the second step uses a higher threshold and stronger edge weighting. This implements a short-horizon coarse-to-detail evidence sequence rather than a repeated static input.

\begin{figure}[ht]
\centering
\includegraphics[width=\linewidth]{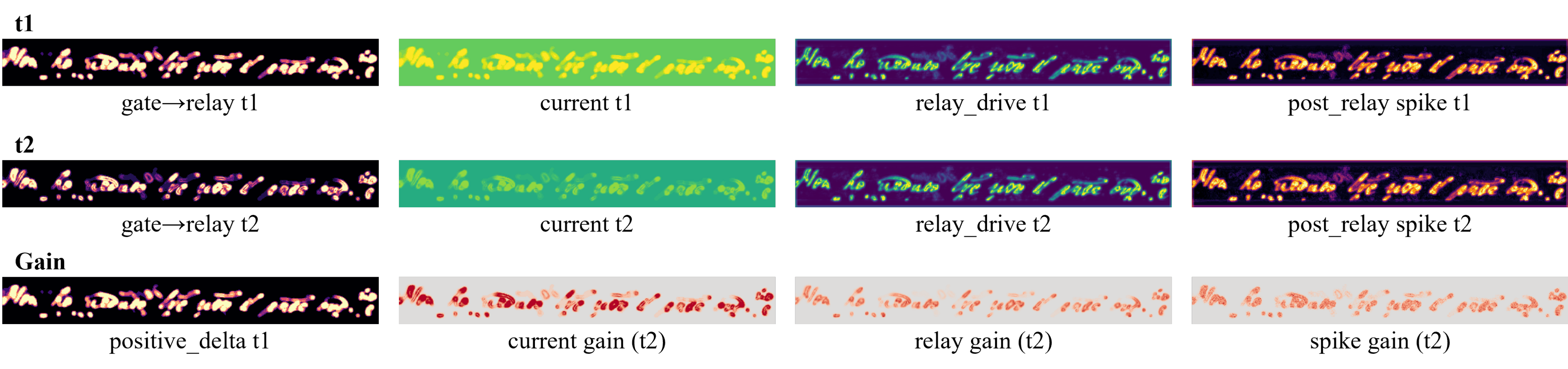}
\caption{
Gate-delta relay visualization. The first two rows show the relay pathway at two timesteps, following the order retinal gate, relay current, relay drive, and post-relay spike response. The last row shows second-step difference maps in current, relay drive, and post-relay spike response relative to a restricted relay variant without the positive gate-delta term.
}
\label{fig:appendix_relay}
\end{figure}

Fig.~\ref{fig:appendix_relay} visualizes the gate-delta relay pathway. The first two rows are organized by timestep and follow the computation sequence from retinal gate to relay current, relay drive, and post-relay spike response. The final row compares the second-step response with a restricted relay variant that removes the positive gate-delta term while retaining gate-magnitude modulation. The visualization shows where late retinal-gate changes alter current modulation and post-relay spiking.

\section{Additional Energy Diagnostics}
\label{app:energy_diagnostics}

This appendix details the operation-level energy accounting used for NeuroInk and analyzes its sensitivity to different MAC/SOP conventions. The main text reports both a convention-aligned mixed MAC/SOP estimate and a stricter hybrid MAC/AC estimate. Following prior SNN energy analyses, we use the 45\,nm CMOS operation costs $E_{\mathrm{MAC}}=4.6$ pJ and $E_{\mathrm{AC}}=0.9$ pJ~\citep{horowitz2014computing}. These values define a theoretical operation-level proxy; they do not include memory movement, sparse scheduling overheads, control-flow overheads, nonlinear-function costs, or hardware utilization effects. All estimates are computed on 500 LAM validation line images resized to $64 \times 512$, using the validation-selected LAM checkpoint. The block-level firing rates are reported in Table~\ref{tab:neuroink_firing_rates}, while the estimates below use operator-level activity factors recorded during evaluation.

Let $\Omega$ denote the set of profiled weighted Conv/Linear operators, including depthwise, pointwise, and projection layers. Let $\mathrm{MAC}_l$ be the dense multiply-and-accumulate count of operator $l$ on the time-expanded computation graph:
\begin{equation}
\mathrm{MAC}_l = T_l \mathrm{MAC}^{(1)}_l ,
\end{equation}
where $\mathrm{MAC}^{(1)}_l$ is the single-execution dense MAC count and $T_l$ is the number of simulation steps or executions for operator $l$. Let $r_l$ denote the mean presynaptic binary spike rate of operator $l$, averaged over images, executions, channels, and spatial or sequence positions in evaluation mode. For operators treated as spike-mediated, the synaptic operation count is estimated as
\begin{equation}
\mathrm{SOP}_l = r_l \mathrm{MAC}_l .
\end{equation}
The dense all-MAC reference keeps the same operator graph and counts all profiled weighted and functional operations as dense MAC-equivalent operations:
\begin{equation}
E_{\mathrm{dense}}
=
E_{\mathrm{MAC}}
\left(
\sum_{l\in\Omega}\mathrm{MAC}_l
+
\mathrm{MAC}_{\mathrm{func}}
\right).
\end{equation}
Here, $\mathrm{MAC}_{\mathrm{func}}$ denotes profiled multiply-add-equivalent arithmetic outside Conv/Linear layers, such as continuous retinal modulation, relay gating, element-wise gates, and non-Conv/Linear aggregation operations. Relative energy gain and reduction are computed as
\begin{equation}
\mathrm{Gain}
=
\frac{E_{\mathrm{dense}}}{E_{\mathrm{method}}},
\qquad
\mathrm{Reduction}
=
1-
\frac{E_{\mathrm{method}}}{E_{\mathrm{dense}}}.
\end{equation}

We report three accounting conventions and two functional-core-aware variants. The first convention is an idealized weight-only all-SOP protocol:
\begin{equation}
E_{\mathrm{M1}}
=
E_{\mathrm{AC}}
\sum_{l\in\Omega}
\mathrm{SOP}_l .
\end{equation}
M1 is optimistic because it excludes dense functional cores and treats all profiled weighted operators as spike-mediated accumulations. It should therefore be interpreted as a lower-bound energy estimate and an upper-bound efficiency estimate. Adding dense functional cores yields
\begin{equation}
E_{\mathrm{M1b}}
=
E_{\mathrm{AC}}
\sum_{l\in\Omega}
\mathrm{SOP}_l
+
E_{\mathrm{MAC}}\mathrm{MAC}_{\mathrm{func}} .
\end{equation}
M1b remains optimistic for hybrid operators whose weighted inputs are not recorded as binary spikes.

The second convention follows common SNN-Transformer accounting: input-encoding weighted operators are counted as dense MACs, while post-encoding weighted operators are counted as firing-rate-weighted SOPs for comparability with prior SNN energy reports:
\begin{equation}
E_{\mathrm{M2}}
=
E_{\mathrm{MAC}}
\sum_{l\in\Omega_{\mathrm{input}}}
\mathrm{MAC}_l
+
E_{\mathrm{AC}}
\sum_{l\in\Omega\setminus\Omega_{\mathrm{input}}}
\mathrm{SOP}_l ,
\end{equation}
where $\Omega_{\mathrm{input}}$ denotes the initial weighted image-encoding operators that operate before spike generation. The functional-core-aware variant is
\begin{equation}
E_{\mathrm{M2b}}
=
E_{\mathrm{MAC}}
\sum_{l\in\Omega_{\mathrm{input}}}
\mathrm{MAC}_l
+
E_{\mathrm{AC}}
\sum_{l\in\Omega\setminus\Omega_{\mathrm{input}}}
\mathrm{SOP}_l
+
E_{\mathrm{MAC}}\mathrm{MAC}_{\mathrm{func}} .
\end{equation}
M2b is reported for convention-aligned comparison because it retains NeuroInk's explicitly profiled functional cores under dense-equivalent accounting while using SOP accounting for post-encoding spike-mediated weighted operators.

The third convention is a conservative mixed MAC/AC protocol. It partitions profiled weighted operators into binary-spike-input operators $\mathcal{S}$ and non-binary-input operators $\mathcal{A}$, with $\mathcal{S}\cup\mathcal{A}=\Omega$ and $\mathcal{S}\cap\mathcal{A}=\emptyset$. An operator is assigned to $\mathcal{S}$ only when its presynaptic activations are binary spike tensors in the recorded evaluation forward graph; otherwise, it is assigned to $\mathcal{A}$:
\begin{equation}
E_{\mathrm{M3}}
=
E_{\mathrm{AC}}
\sum_{l\in\mathcal{S}}
\mathrm{SOP}_l
+
E_{\mathrm{MAC}}
\sum_{l\in\mathcal{A}}
\mathrm{MAC}_l
+
E_{\mathrm{MAC}}\mathrm{MAC}_{\mathrm{func}} .
\end{equation}
M3 is stricter than M2b because AC costs are assigned only when the recorded presynaptic activations are binary spikes; all non-binary weighted computation and continuous-valued functional cores remain under MAC-equivalent accounting.

\begin{table}[t]
\centering
\caption{Theoretical operation-level energy estimates under different accounting protocols on 500 LAM validation line images.}
\label{tab:app_energy_protocol_results}
\setlength{\tabcolsep}{4.2pt}
\renewcommand{\arraystretch}{1.08}
\small
\begin{tabular}{lccc}
\toprule
Protocol & Est. energy & Rel. gain & Reduction \\
 & (mJ/image) &  &  \\
\midrule
Dense all-MAC reference & 838.06 & 1.00$\times$ & 0.00\% \\
M1: weight-only all-SOP & 21.24 & 39.45$\times$ & 97.47\% \\
M1b: all-SOP + functional MAC & 21.94 & 38.19$\times$ & 97.38\% \\
M2: input-MAC + post-SOP & 27.69 & 30.26$\times$ & 96.70\% \\
M2b: input-MAC + post-SOP + functional MAC & 28.39 & 29.52$\times$ & 96.61\% \\
M3: conservative mixed MAC/AC & 456.36 & 1.84$\times$ & 45.55\% \\
\bottomrule
\end{tabular}
\vspace{-4pt}
\end{table}

Table~\ref{tab:app_energy_protocol_results} quantifies the sensitivity of the estimated operation-level energy to the MAC/SOP accounting convention. M1 is an idealized lower bound. M2 follows the convention-aligned SNN-Transformer estimate in which post-encoding weighted operators are treated as spike-triggered accumulations. M2b adds explicitly profiled functional cores to this convention-aligned estimate. M3 provides a stricter hybrid-model estimate that avoids assigning AC costs to non-binary weighted computation. Thus, M2b supports comparison with prior SNN energy reports, whereas M3 characterizes a more conservative deployment interpretation of the same model.

\begin{wraptable}{r}{0.52\linewidth}
\vspace{-14pt}
\centering
\caption{
Conservative MAC/AC split of profiled weighted Conv/Linear operation counts under M3. Share denotes the fraction of dense weighted-operation counts before firing-rate scaling.
}
\label{tab:app_mac_ac_split}
\setlength{\tabcolsep}{4.2pt}
\renewcommand{\arraystretch}{1.06}
\footnotesize
\begin{tabular}{lcc}
\toprule
Operation type & Dense-op share & Accounting \\
\midrule
Binary-spike-input & 46.32\% & AC-based SOP \\
Non-binary-input & 53.68\% & Dense MAC \\
\bottomrule
\end{tabular}
\vspace{-8pt}
\end{wraptable}

The gap between M2b and M3 quantifies the sensitivity of NeuroInk's estimated energy to whether hybrid post-encoding weighted operators are treated as SOPs or retained as dense MACs. As shown in Table~\ref{tab:app_mac_ac_split}, 46.32\% of the profiled dense weighted-operation count is assigned to binary-spike-input operators under the conservative criterion, while 53.68\% remains non-binary-input computation. This split is consistent with the architectural boundary used throughout the paper: NeuroInk is spike-oriented and activity-sparse in major post-relay branches, but it is not a fully event-driven recognizer.

\begin{table}[t]
\centering
\caption{Stage-wise estimated operation-level energy breakdown under dense all-MAC, M2b, and conservative M3 accounting. Values are reported per image.}
\label{tab:app_stage_energy_breakdown}
\setlength{\tabcolsep}{3.2pt}
\renewcommand{\arraystretch}{1.08}
\small
\begin{tabular}{lccccc}
\toprule
Stage & All-MAC & M2b & M3 & M2b share & M3 share \\
 & (mJ/img.) & (mJ/img.) & (mJ/img.) &  &  \\
\midrule
Stem & 6.11 & 6.11 & 6.11 & 21.53\% & 1.34\% \\
V1/Stage1 & 145.77 & 3.43 & 25.68 & 12.07\% & 5.63\% \\
V2/Stage2 & 116.95 & 2.90 & 84.00 & 10.21\% & 18.41\% \\
V4/Stage3 + DualRes & 528.59 & 13.61 & 309.77 & 47.93\% & 67.88\% \\
Height readout & 0.74 & 0.049 & 0.74 & 0.17\% & 0.16\% \\
Positional encoding & 0.007 & 0.001 & 0.007 & $<0.01$\% & $<0.01$\% \\
Association blocks & 39.39 & 2.22 & 29.55 & 7.83\% & 6.48\% \\
Auxiliary head & 0.45 & 0.072 & 0.45 & 0.25\% & 0.10\% \\
Final readout & 0.041 & 0.002 & 0.041 & 0.01\% & 0.01\% \\
\bottomrule
\end{tabular}
\vspace{-4pt}
\end{table}

Table~\ref{tab:app_stage_energy_breakdown} decomposes the estimated per-image operation energy by architectural stage. Under M2b, Stage3 + DualRes is the largest component, accounting for 47.93\% of the estimated energy, followed by the initial stem with 21.53\%. Under the stricter M3 protocol, Stage3 + DualRes accounts for 67.88\% of the conservative mixed energy, followed by Stage2 with 18.41\%. Under these proxy estimates, the dominant residual cost comes from the high-channel two-dimensional visual encoder, while the CTC readout and the one-dimensional association blocks contribute comparatively small fractions under both M2b and M3.

\section{Deployment Boundary and Hardware Path}
\label{app:deployment_boundary}

The preceding energy estimates are operation-level proxies, not measurements
from a deployed OCR accelerator. They should therefore be read as delimiting
which parts of the forward graph are eligible for spike-aware accounting.
NeuroInk is a spike-oriented hybrid recognizer: binary spike-state subgraphs are
the components that may benefit from event-driven or sparse-accumulation
execution, whereas retinal evidence construction, relay arithmetic, dense
traces, normalization, compact readout, classification, and CTC collapse remain
continuous or symbolic operations.

This distinction is reflected in the M2b and M3 protocols in
Table~\ref{tab:app_energy_protocol_results}. M2b uses a broader SNN-style
accounting rule: post-encoding weighted operators are counted as
firing-rate-weighted synaptic operations, while profiled functional cores remain
dense MAC-equivalent operations. M3 uses a stricter operator-eligibility rule:
AC/SOP costs are assigned only to operators whose recorded presynaptic
activations are binary spikes, and non-binary weighted operators and continuous
functional cores remain under MAC-equivalent accounting. The M2b--M3 gap
therefore reflects the dependence of the proxy estimate on the chosen
spike-operator boundary, rather than a measured hardware effect.

A possible implementation partitions fixed-point retinal preprocessing,
spike-input GLIF and synaptic kernels, and dense sequence readout across suitable
processing units. As in M3 accounting, AC/SOP eligibility requires recorded
binary presynaptic inputs.

This partition remains a proposal, not a deployed system. Hardware
measurements of latency and energy would require operator lowering, fixed-point
calibration, and accounting for memory traffic, sparse scheduling, and
host--accelerator transfers.


\newpage
\section*{NeurIPS Paper Checklist}

\begin{enumerate}

\item {\bf Claims}
    \item[] Question: Do the main claims made in the abstract and introduction accurately reflect the paper's contributions and scope?
    \item[] Answer: \answerYes{}
    \item[] Justification: The abstract and introduction describe the proposed spike-oriented handwritten text recognition architecture, the evaluated datasets and metrics, and the intended scope of the empirical claims. The recognition and efficiency claims are supported by the experimental results and ablations, and the energy claim is stated under the reported operation-level MAC/AC proxy rather than as measured hardware energy.

\item {\bf Limitations}
    \item[] Question: Does the paper discuss the limitations of the work performed by the authors?
    \item[] Answer: \answerYes{} 
    \item[] Justification: The paper discusses the main limitations of the work, including the restricted evaluation scope of line-level handwritten text recognition, the use of an operation-level energy proxy instead of direct neuromorphic hardware measurements, and the hybrid rather than fully spike-driven nature of the architecture.

\item {\bf Theory assumptions and proofs}
    \item[] Question: For each theoretical result, does the paper provide the full set of assumptions and a complete (and correct) proof?
    \item[] Answer: \answerNA{}
\item[] Justification: The paper does not present theoretical theorems or formal proof-based claims. The mathematical notation is used to describe the model architecture and training objective rather than to establish theoretical results.

    \item {\bf Experimental result reproducibility}
    \item[] Question: Does the paper fully disclose all the information needed to reproduce the main experimental results of the paper to the extent that it affects the main claims and/or conclusions of the paper (regardless of whether the code and data are provided or not)?
    \item[] Answer: \answerYes{}
\item[] Justification: The paper provides the architecture specification, dataset setup, preprocessing protocol, training configuration, decoding strategy, evaluation metrics, and ablation settings needed to reproduce the main experimental conclusions. Additional implementation and energy-estimation details are provided in the appendix.

\item {\bf Open access to data and code}
    \item[] Question: Does the paper provide open access to the data and code, with sufficient instructions to faithfully reproduce the main experimental results, as described in supplemental material?
    \item[] Answer: \answerYes{}
\item[] Justification: The evaluated datasets are existing public or externally available benchmarks, and the supplementary material includes anonymized code and instructions for reproducing the main training and evaluation pipelines. Dataset access and preprocessing steps are described in the experimental setup.

\item {\bf Experimental setting/details}
    \item[] Question: Does the paper specify all the training and test details (e.g., data splits, hyperparameters, how they were chosen, type of optimizer) necessary to understand the results?
    \item[] Answer: \answerYes{}
\item[] Justification: The experimental section specifies the datasets, input resolution, metrics, decoding protocol, model configuration, optimizer and training settings, and the controlled settings used in the ablation studies. Full details needed to interpret the reported results are included in the main paper or appendix.

\item {\bf Experiment statistical significance}
    \item[] Question: Does the paper report error bars suitably and correctly defined or other appropriate information about the statistical significance of the experiments?
    \item[] Answer: \answerNo{}
\item[] Justification: The paper reports deterministic benchmark metrics and controlled ablations, but it does not report confidence intervals, error bars, or repeated-run statistics for all main experiments. This is mainly due to the computational cost of training the full OCR models, and the paper focuses on consistent evaluation under fixed dataset splits and decoding protocols.

\item {\bf Experiments compute resources}
    \item[] Question: For each experiment, does the paper provide sufficient information on the computer resources (type of compute workers, memory, time of execution) needed to reproduce the experiments?
    \item[] Answer: \answerYes{}
\item[] Justification: The paper reports the hardware configuration used for the experiments, including GPU type, memory, and the approximate training or evaluation cost of the main runs. The appendix provides additional information about the computational setting used to reproduce the reported results.
    
\item {\bf Code of ethics}
    \item[] Question: Does the research conducted in the paper conform, in every respect, with the NeurIPS Code of Ethics \url{https://neurips.cc/public/EthicsGuidelines}?
    \item[] Answer: \answerYes{}
\item[] Justification: The research uses existing handwritten text recognition benchmarks and does not involve deceptive studies, unsafe data collection, or deployment on human subjects. The work is presented as an offline recognition model and follows the relevant ethical requirements for reproducible empirical machine learning research.

\item {\bf Broader impacts}
    \item[] Question: Does the paper discuss both potential positive societal impacts and negative societal impacts of the work performed?
    \item[] Answer: \answerYes{}
\item[] Justification: The paper discusses potential positive impacts such as more efficient handwritten document recognition and lower-cost document digitization, as well as possible negative impacts related to privacy, surveillance, recognition errors, and uneven performance across writing styles or languages.
    
\item {\bf Safeguards}
    \item[] Question: Does the paper describe safeguards that have been put in place for responsible release of data or models that have a high risk for misuse (e.g., pre-trained language models, image generators, or scraped datasets)?
    \item[] Answer: \answerNA{}
\item[] Justification: The paper does not release a high-risk generative model, a scraped dataset, or an asset with substantial dual-use misuse risk. The work focuses on handwritten text recognition using existing benchmark datasets.

\item {\bf Licenses for existing assets}
    \item[] Question: Are the creators or original owners of assets (e.g., code, data, models), used in the paper, properly credited and are the license and terms of use explicitly mentioned and properly respected?
    \item[] Answer: \answerYes{}
\item[] Justification: The paper cites the original sources of the existing datasets, evaluation protocols, and software components used in the experiments, and describes the applicable access conditions or licenses where available. No existing asset is redistributed beyond the terms under which it is made available.

\item {\bf New assets}
    \item[] Question: Are new assets introduced in the paper well documented and is the documentation provided alongside the assets?
    \item[] Answer: \answerYes{}
\item[] Justification: The submitted supplementary code is documented with instructions for environment setup, data preparation, training, and evaluation. The paper does not introduce a new dataset, and all experiments are based on existing benchmarks.

\item {\bf Crowdsourcing and research with human subjects}
    \item[] Question: For crowdsourcing experiments and research with human subjects, does the paper include the full text of instructions given to participants and screenshots, if applicable, as well as details about compensation (if any)? 
    \item[] Answer: \answerNA{}
\item[] Justification: The paper does not involve crowdsourcing experiments or direct research with human subjects. The experiments use existing handwritten text recognition benchmark datasets.

\item {\bf Institutional review board (IRB) approvals or equivalent for research with human subjects}
    \item[] Question: Does the paper describe potential risks incurred by study participants, whether such risks were disclosed to the subjects, and whether Institutional Review Board (IRB) approvals (or an equivalent approval/review based on the requirements of your country or institution) were obtained?
    \item[] Answer: \answerNA{}
\item[] Justification: The paper does not involve new human-subject experiments, participant recruitment, or newly collected personal data requiring IRB or equivalent review. The evaluation is conducted on existing benchmark datasets.

\item {\bf Declaration of LLM usage}
    \item[] Question: Does the paper describe the usage of LLMs if it is an important, original, or non-standard component of the core methods in this research? Note that if the LLM is used only for writing, editing, or formatting purposes and does \emph{not} impact the core methodology, scientific rigor, or originality of the research, declaration is not required.
    \item[] Answer: \answerNA{}
\item[] Justification: The core method, experiments, and originality of the research do not involve LLMs as an important or non-standard component. Any incidental use of writing or editing tools, if any, does not affect the scientific methodology or experimental results.

\end{enumerate}

\end{document}